\documentclass[letterpaper]{article} 
\usepackage{aaai2027}  
\usepackage[hyphens]{url}  
\usepackage{graphicx} 
\usepackage{natbib}  
\usepackage{caption} 
\usepackage{algorithm}
\usepackage{algorithmic}

\usepackage{newfloat}
\usepackage{listings}
\DeclareCaptionStyle{ruled}{labelfont=normalfont,labelsep=colon,strut=off} 
\floatstyle{ruled}
\newfloat{listing}{tb}{lst}{}
\floatname{listing}{Listing}

\usepackage{booktabs}
\usepackage{amsmath}
\usepackage{amssymb}
\usepackage{multirow}
\usepackage{tabularx}
\usepackage[table]{xcolor}
\definecolor{overallcolor}{RGB}{220,235,255}
\newcommand{\yrq}[1]{#1}
\newcommand{\yrqf}[1]{#1}
\newcommand{\refto}{${\scriptstyle\rightarrow}$} 
\nocopyright 

\title{Ground3: Large Multimodal Model for Grounded Detection across Optical, SAR, and Text Modalities}
\author{
    Ruiqing Yu\textsuperscript{\rm 1,2},
    Jiancheng Pan\textsuperscript{\rm 3},
    Yanxing Liu\textsuperscript{\rm 4},
    Jiuniu Wang\textsuperscript{\rm 5},
    Wenjia Xu\textsuperscript{\rm 1,2}\corresponding
}
\affiliations{
    \textsuperscript{\rm 1}State Key Laboratory of Networking and Switching Technology, Beijing University of Posts and Telecommunications\\
    \textsuperscript{\rm 2}Beijing Key Laboratory of Convergent Communications and Networking Technologies in LEO Satellite Systems\\
    \textsuperscript{\rm 3}Tsinghua University\\
    \textsuperscript{\rm 4}Chongqing Ant Consumer Finance Co., Ltd.\\
    \textsuperscript{\rm 5}City University of Hong Kong\\
    \{yuruiqing, xuwenjia\}@bupt.edu.cn, jiancheng.pan.plus@gmail.com, liuyanxing.lyx@myxiaojin.cn, jiuniwang2-c@my.cityu.edu.hk
}

\begin{document}

\maketitle
\begin{abstract}
Multimodal large language models (MLLMs) are increasingly applied to remote-sensing~(RS) grounding, but existing approaches remain confined to text reference-guided grounding; visual reference-guided grounding offers a flexible complement that remote-sensing MLLMs have yet to acquire, particularly across the heterogeneous optical (OPT) and SAR sensing modalities. We therefore propose \textbf{Multimodal Reference-Guided Grounding}, unifying visual- and text-reference-guided grounding across OPT, SAR, and text. We construct \textbf{Ground3-Bench}, a manually verified benchmark covering six reference--target settings, and \textbf{Ground3-160K}, a large-scale training dataset with both visual and text references. Since fine-tuning on such data alone still falls short on cross-modal grounding, we propose \textbf{Ground3}, trained with a three-stage pipeline: a reference-guided grounding warmup establishes basic task capability; Contrastive Alignment via Modality Experts applies multi-level InfoNCE alignment to paired OPT--SAR representations while modality experts absorb the alignment-grounding interference; and Modality-Aware GRPO (MA-GRPO) optimizes box-level localization directly, with IoU-based soft-F1 rewards for OPT targets and DIoU-based rewards for SAR targets. Ground3 achieves the strongest overall performance on Ground3-Bench, reaching 76.9\%/75.6\% overall F1 under visual/text references, exceeding the strongest fine-tuned baseline by 9.3/9.5 points. We additionally propose a training-free Reference Token Compression strategy that discards background-dominated reference tokens, cutting LLM computation by 48.4\% while matching the full-token F1.
\end{abstract}

\begin{links}
    \link{Code}{https://github.com/IntelliSensing/Ground3}
\end{links}

\section{Introduction}
\label{sec:intro}

\begin{figure}[t]
    \centering
    \includegraphics[width=1.0\linewidth]{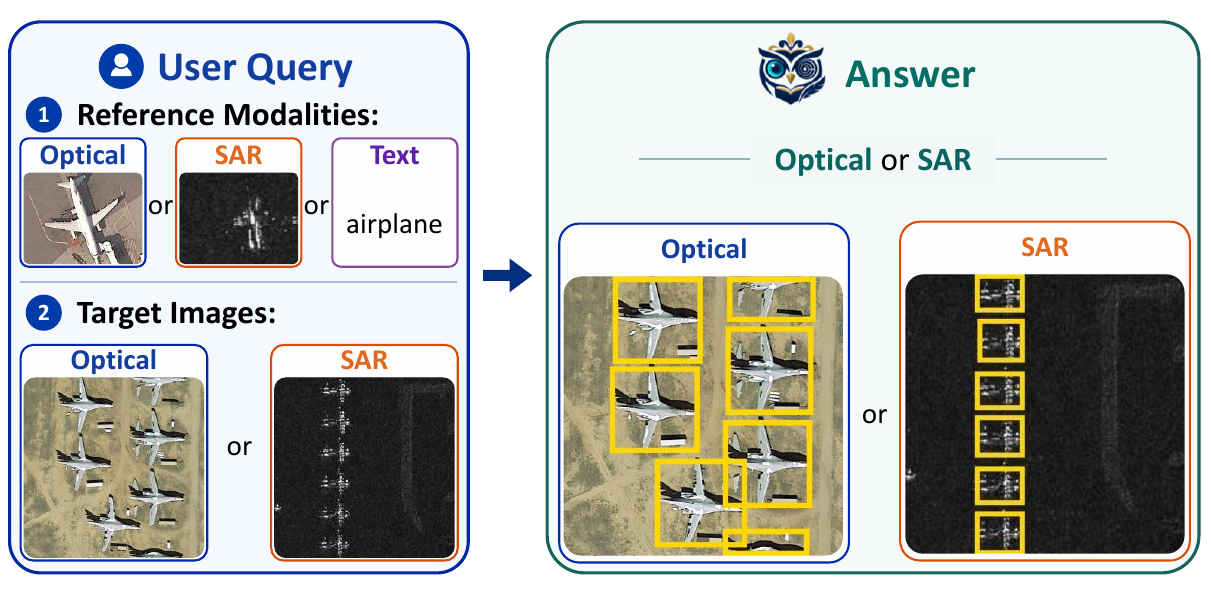}
    \caption{\textbf{Multimodal Reference-Guided Grounding.} A reference, which is either a category name or an OPT/SAR image with the instance boxed in red, indicates the object category to localize in an OPT or SAR target image.}
    \label{fig:teaser}
\end{figure}

\begin{figure*}[!t]
    \centering
    \includegraphics[width=1\linewidth]{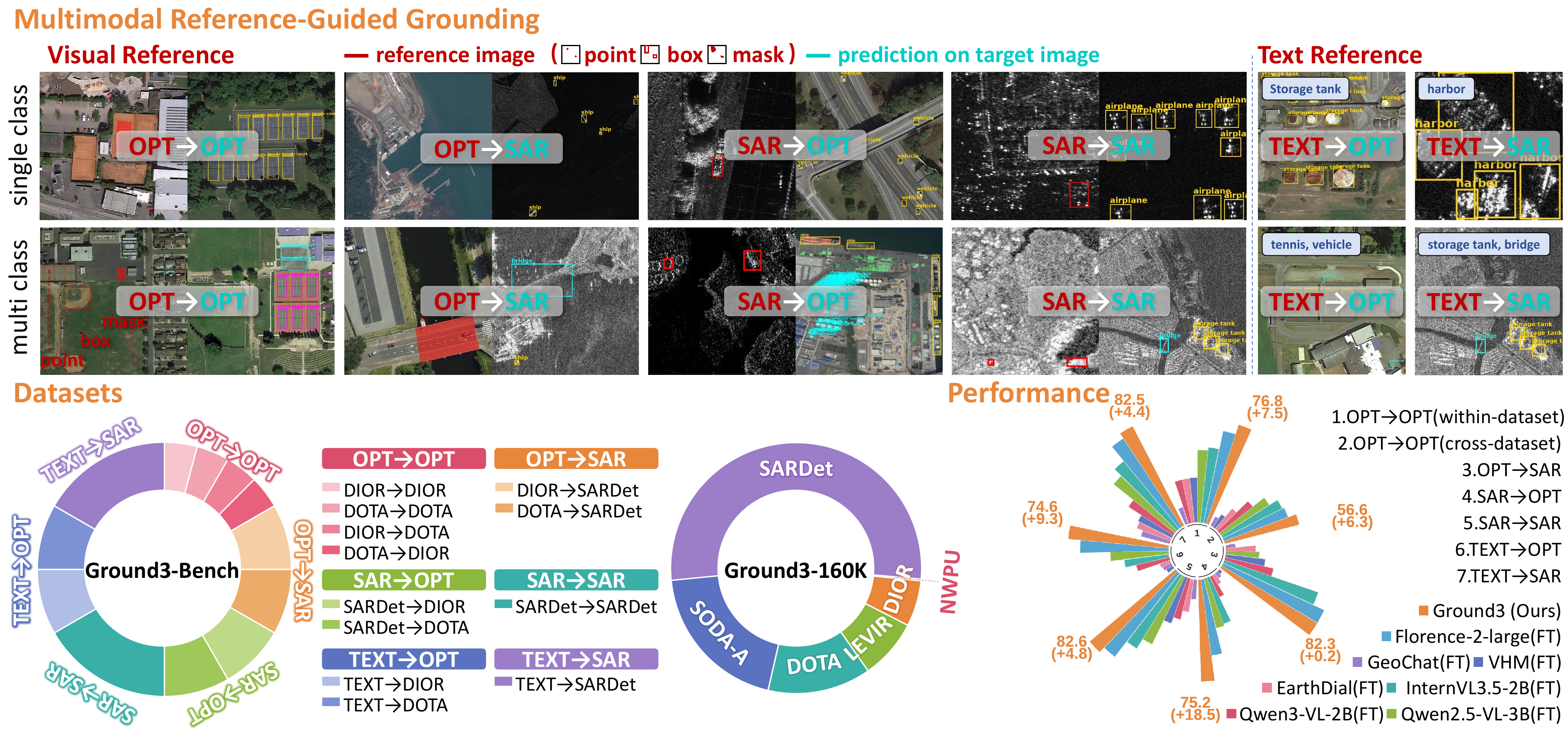}
    \caption{\textbf{Overview of the proposed task, datasets, and model performance.} Top: example single- and multi-class reference--target pairs across all six settings; red marks the reference image and its visual prompt (point, box, or mask, see icons), cyan marks predicted boxes on the target image. Bottom left: dataset composition of \textbf{Ground3-Bench} and \textbf{Ground3-160K}, colored by reference--target setting; each ring segment is further broken down by source dataset pair. Bottom right: Ground3 ranks first in all seven reported results among fine-tuned comparison models, each shown in a distinct color (see legend); parenthetical values are the F1 margin (\%) over the runner-up.
}
\label{fig:overview}
\end{figure*}

Multimodal Large Language Models (MLLMs) are playing an increasingly important role in remote-sensing object grounding, localizing objects in complex scenes via provided references~\cite{zhang2025earthmarker,li2025lmmrotate}. Existing methods, however, rely almost exclusively on text references to specify the target category~\cite{li2024lpva,lan2024lqvg,li2026rscovlm}. Text is flexible and explicit, but it requires users to recognize and name the object of interest, which is difficult when the category is unfamiliar or visually ambiguous. In natural images, visual references have therefore been adopted as a complement that conveys category and appearance directly from an observed object~\cite{zhan2025griffonv2}, a capability remote-sensing MLLMs~\cite{li2026geochrono,zou2026self} have yet to acquire.

Remote-sensing imagery is routinely acquired by heterogeneous sensors~\cite{pan2026perception}, particularly optical (OPT) and synthetic aperture radar (SAR), whose imaging mechanisms and visual characteristics differ substantially. We therefore propose \textbf{Multimodal Reference-Guided Grounding}, a task unifying visual and text reference-guided grounding across OPT, SAR, and TEXT, as illustrated in \yrqf{Figure}~\ref{fig:teaser}. Visual reference-guided grounding covers both \textbf{in-modal} settings, where reference and target are both optical (OPT\refto{}OPT) or both SAR (SAR\refto{}SAR), and \textbf{cross-modal} settings (OPT\refto{}SAR and SAR\refto{}OPT). In-modal grounding retrieves all instances matching a reference across images taken by different sensors and conditions, including all-weather, day-and-night workflows where only SAR is available; cross-modal grounding lets an optical reference localize targets in hard-to-read SAR scenes without SAR expertise (OPT\refto{}SAR), or queries a target first captured in SAR against optical imagery that is far easier to recognize (SAR\refto{}OPT), supporting identification and follow-up search~\cite{zhang2022sar2opt,wang2025cross}. Together with text reference-guided grounding on optical and SAR targets (TEXT\refto{}OPT and TEXT\refto{}SAR), the task comprises six settings, as illustrated in \yrqf{Figure}~\ref{fig:overview}.

This new task raises an immediate question: \textit{can existing MLLMs, including those specialized for remote sensing, already accomplish it?} To evaluate this, we construct \textbf{Ground3-Bench}, a benchmark for Multimodal Reference-Guided Grounding with six reference--target settings and 6{,}000 manually verified samples built from DIOR, DOTA, and SARDet-100K. For training, we further construct \textbf{Ground3-160K}, which pairs over 160K reference--target samples from six public remote-sensing datasets under the same protocol, providing both visual and text references. On this benchmark we evaluate two groups of models: natural-domain MLLMs (Florence-2-large~\cite{xiao2024florence}, Qwen2.5/3-VL~\cite{bai2025qwen2.5vl,bai2025qwen3vl}, InternVL3/3.5~\cite{zhu2025internvl3,wang2025internvl35}) and RS-MLLMs (GeoChat~\cite{kuckreja2024geochat}, VHM~\cite{pang2025vhm}, EarthDial~\cite{soni2025earthdial}). Even after fine-tuning on Ground3-160K, existing MLLMs remain insufficient.

Analyzing these failures reveals gaps that a single fine-tuning stage does not close. First, supervised fine-tuning never explicitly aligns the OPT and SAR representations. Second, token-level supervision optimizes box quality only indirectly; and even with reinforcement learning, SAR targets are small and sparse, so predicted boxes often have no overlap with the ground truth, in which case an ordinary IoU-based reward is zero for entire rollout groups and yields vanishing gradients. Third, visual reference-guided grounding feeds the model two large remote-sensing images, and most reference tokens depict background irrelevant to the prompted object. To address these challenges, we propose \textbf{Ground3}, to our knowledge the first MLLM for multimodal reference-guided grounding in remote sensing. After a \emph{reference-guided grounding warmup} that instills the basic grounding format via supervised fine-tuning on Ground3-160K, Ground3 addresses the three challenges in turn. For the first challenge, \textbf{Contrastive Alignment via Modality Experts} explicitly aligns the OPT and SAR representations, with modality experts mitigating the conflicting gradients. For the second challenge, \textbf{Modality-Aware GRPO (MA-GRPO)} adapts GRPO to this task with an IoU-based soft-F1 reward for OPT targets and a distance-aware DIoU-based variant for SAR targets. For the third challenge, a training-free \textbf{Reference Token Compression} strategy discards background-redundant reference tokens at inference, reducing LLM computation. Extensive experiments show that Ground3 achieves consistently strong performance on Ground3-Bench, substantially outperforming fine-tuned natural-domain and RS-MLLM baselines.

Our contributions are summarized as follows:
\begin{enumerate}

\item We propose \textbf{Multimodal Reference-Guided Grounding}, a task unifying visual and text reference-guided grounding across OPT, SAR, and TEXT, with \textbf{Ground3-Bench} for evaluation and \textbf{Ground3-160K} for training.

\item We propose \textbf{Ground3}, a unified MLLM trained with a three-stage pipeline (reference-guided grounding warmup, \textbf{Contrastive Alignment via Modality Experts}, and \textbf{MA-GRPO}) that outperforms all fine-tuned baselines on Ground3-Bench.

\item We propose a training-free \textbf{Reference Token Compression} strategy that removes redundant visual-reference tokens, reducing LLM computation while preserving grounding performance.
\end{enumerate}

\section{Related Works}
\label{sec:related}

\noindent \textbf{Traditional Object Grounding.}
Traditional grounding has advanced rapidly in object detection~\cite{pan2025enhance,li2025semantic} and phrase grounding~\cite{li2026phrase}. Early open-vocabulary methods (e.g., ViLD~\cite{gu2021open}, RegionCLIP~\cite{zhong2022regionclip}, GLIP~\cite{li2022glip}) align region--text similarity via image--text pre-training, while recent Transformer detectors (e.g., GroundingDINO~\cite{liu2024grounding}, LAE-DINO~\cite{pan2025locate}) enhance vision--language interaction with text queries.
Following this trend, remote-sensing grounding builds referring-expression benchmarks such as RSVG~\cite{zhan2023rsvg} and adopts language-guided Transformers (e.g., LPVA~\cite{li2024lpva}, LQVG~\cite{lan2024lqvg}, Efficient GroundingDINO~\cite{hu2025efficient}) for high-resolution scenes with extreme scale variation. Visual prompts provide a complementary form of category specification: T-Rex2~\cite{jiang2024trex2} detects objects from box or point exemplars, while VRP-SAM~\cite{sun2024vrpsam} and ViRefSAM~\cite{bi2025virefsam} segment targets from annotated reference images~\cite{pan2026v}\yrq{; OpenRSD~\cite{huang2025openrsd} and RS-MPOD~\cite{yang2026rsmpod} accept exemplar prompts for optical remote-sensing detection}. However, these models are detection or segmentation specialists operating within a single visual modality, and none supports reference transfer between optical and SAR.

\noindent \textbf{MLLM-based Object Grounding.}
Recent advances in MLLMs have made grounding promising, but the core challenge~\cite{fu2025ntire,qiu2026second} remains how to model box regression autoregressively. Methods such as Pix2seq~\cite{chen2021pix2seq}, Shikra~\cite{chen2023shikra}, and Florence-2~\cite{xiao2024florence} represent box coordinates as generation targets, aligning detection with the native generation paradigm of LLMs, while Griffon~v2~\cite{zhan2025griffonv2} further introduces visual-language co-referring, combining visual exemplars with text to specify the object class. But these methods remain confined to natural images. Extending them to remote sensing is hindered by limited large-scale annotations and complex scenes; RSCoVLM~\cite{li2026rscovlm} narrows this gap through dynamic-resolution multi-task learning and Zoom-in Chain reasoning, substantially improving text reference-guided grounding in remote sensing. \yrq{Grounding from a visual reference in another image}, however, remains unaddressed \yrq{by remote-sensing MLLMs}: existing \yrq{ones} are limited to text-only instructions and single-modality image inputs, while visual-prompting remote-sensing MLLMs such as EarthMarker~\cite{zhang2025earthmarker} \yrq{and EarthGPT-X~\cite{zhang2025earthgptx} use visual prompts to describe, refer to, or segment the object marked in the same image, rather than to localize all same-category instances in another image}. We therefore introduce Multimodal Reference-Guided Grounding, supporting both text and visual references; to our knowledge, it is the first MLLM task to ground objects from \yrq{cross-image} visual references across optical and SAR imagery.

\section{Benchmark and Dataset}
\label{sec:dataset}

\begin{figure*}[!t]
    \centering
    \includegraphics[width=1\linewidth]{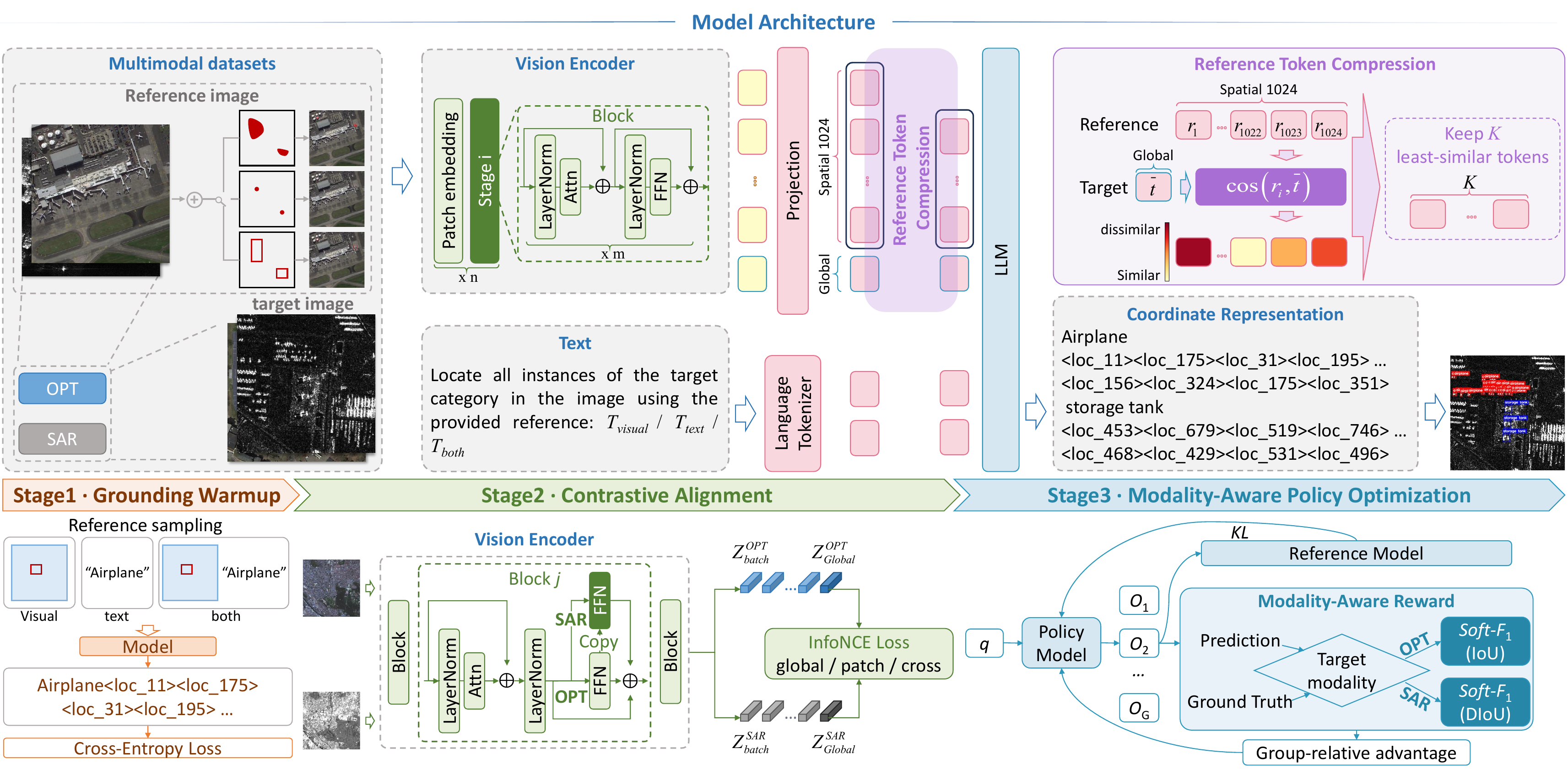}
    \caption{\textbf{Ground3 framework for Multimodal Reference-Guided Grounding.} Stage~1 (grounding warmup) establishes reference-guided grounding across visual, text, and joint visual-text references; Stage~2 (contrastive alignment) combines multi-level OPT--SAR contrastive learning with modality experts to reduce interference between alignment and grounding; and Stage~3 (modality-aware policy optimization, MA-GRPO) directly optimizes localization with modality-aware rewards. At inference, training-free Reference Token Compression removes redundant reference tokens.}
    \label{fig:architecture}
\end{figure*}

We construct a benchmark and training dataset for Multimodal Reference-Guided Grounding across OPT, SAR, and TEXT. Each sample is a triplet of (i) a reference input, which depending on the task setting is either a visual reference (an OPT or SAR image containing a prompted object with a bounding box, point, or mask) or a text reference (the category name in natural language);
(ii) a target image: a remote-sensing image~(OPT or SAR) where the model must localize all instances matching the reference, and (iii) ground-truth (GT) annotations: bounding boxes and category labels on the target image. The construction pipeline proceeds as:
\begin{itemize}
    \item[] \textbf{(1) Category alignment.} Due to category-set and naming differences across datasets, we first build a unified category mapping to align semantically consistent classes (full mapping in the Appendix).
    \item[] \textbf{(2) Rule-based reference--target pairing.} For each target image, we obtain its annotated category set $\mathcal{C}$, sample one or more categories, and retrieve a reference image from the specified dataset/modality containing the queried categories, while retaining their names as textual labels.
    \item[] \textbf{(3) Quality control.} We balance samples across modality configurations and manually inspect all benchmark samples. Samples are excluded if the reference object is truncated at the image border, too small to reliably recognize, or barely visible in SAR imagery due to weak backscatter and speckle noise (examples in the Appendix).
\end{itemize}

\noindent \textbf{Ground3-Bench.}
We build \textbf{Ground3-Bench}, a comprehensive benchmark for evaluating Multimodal Reference-Guided Grounding. The benchmark is built from three representative remote-sensing detection datasets: DIOR~\cite{li2019dior} and DOTA~\cite{xia2018dota} for optical (OPT) imagery, and SARDet-100K~\cite{li2024sardet} for SAR imagery.

As shown in \yrqf{Figure}~\ref{fig:overview}, Ground3-Bench evaluates models under six reference--target modality settings with 1{,}000 samples each. Under visual reference, \textbf{OPT\refto{}OPT} evaluates within-dataset grounding~(DIOR\refto{}DIOR, DOTA\refto{}DOTA) and cross-dataset grounding~(DIOR${\scriptstyle\leftrightarrow}$DOTA), while \textbf{SAR\refto{}SAR} covers both within-dataset and cross-dataset grounding since SARDet-100K blends multiple SAR sources; \textbf{OPT\refto{}SAR} and \textbf{SAR\refto{}OPT} further introduce cross-modal evaluation between optical and SAR images. Under text reference, \textbf{TEXT\refto{}OPT} and \textbf{TEXT\refto{}SAR} replace the visual reference with the category name, evaluating text reference-guided grounding on optical and SAR targets, respectively. Ground3-Bench is constructed from the \emph{test} splits of DIOR and SARDet-100K, and the \emph{validation} split of DOTA. In total, the benchmark comprises 6{,}000 samples, involving about 10{,}000 image inputs and nearly 68K annotated target boxes.

\noindent \textbf{Ground3-160K.}
We build \textbf{Ground3-160K}, a large-scale dataset for training models on Multimodal Reference-Guided Grounding, built following the same protocol above. It contains approximately 160K reference--target samples over 27 object categories. As shown in \yrqf{Figure}~\ref{fig:overview}, Ground3-160K is built from six public remote-sensing datasets, including NWPU-VHR-10~\cite{cheng2014nwpu}, LEVIR~\cite{zou2018levir}, DIOR, DOTA, SODA-A~\cite{cheng2023soda}, and SARDet-100K. Specifically, we use the \emph{trainval} splits of DIOR and SARDet-100K and the \emph{train} splits of the remaining four datasets, ensuring no Ground3-Bench image \yrqf{appears in training} (see Appendix).

\section{Ground3}
\label{sec:model}
Ground3 accomplishes Multimodal Reference-Guided Grounding across the six reference--target settings introduced in Sec.~\ref{sec:intro}. As illustrated in \yrqf{Figure}~\ref{fig:architecture}, it couples a unified autoregressive grounding framework with a reference input scheme (Base Framework), a three-stage training pipeline, and a training-free Reference Token Compression module that further reduces computation.

\subsection{Base Framework}
\label{sec:encoding}
Ground3 encodes the reference and target images with a shared visual encoder, concatenates the visual tokens with the tokenized instruction, and autoregressively decodes the grounding result \yrqf{as quantized location tokens; the instruction templates and coordinate tokens are detailed in the Appendix}.

\noindent \textbf{Reference and Target Visual Encoding.}
Given a reference image $I_r$ and a target image $I_t$ (each can be OPT or SAR; single-channel SAR is replicated to three channels), a visual prompt $P_\tau$ ($\tau \in \{\text{BBox}, \text{Point}, \text{Mask}\}$) is rendered onto the reference to produce $\tilde{I}_r = \mathcal{R}(I_r, P_\tau)$. A shared DaViT-based visual encoder~\cite{ding2022davit} and projection layer map the two images into reference and target token sequences:
\begin{equation}
\mathbf{r}=\mathcal{P}\!\left(\mathcal{F}_{\mathrm{vis}}(\tilde{I}_r)\right),\quad
\mathbf{t}=\mathcal{P}\!\left(\mathcal{F}_{\mathrm{vis}}(I_t)\right),
\end{equation}
where $\mathbf{r}=[\bar{\mathbf{r}},\mathbf{r}_1,\ldots,\mathbf{r}_{N_s}]$ and $\mathbf{t}=[\bar{\mathbf{t}},\mathbf{t}_1,\ldots,\mathbf{t}_{N_s}]$ each contain one global token and $N_s{=}1024$ spatial tokens. OPT and SAR share this encoding pipeline during warmup. With the target placed first, visual and joint references use $\mathbf{X}_{\mathrm{vis}}=[\mathbf{t};\mathbf{r}]$, whereas text references use $\mathbf{X}_{\mathrm{vis}}=\mathbf{t}$.

\subsection{Training Pipeline for Multimodal Reference-Guided Grounding}
\label{sec:pipeline}
As shown in \yrqf{Figure}~\ref{fig:architecture}, Ground3 is trained in three stages: a reference-guided grounding warmup instills the task format, contrastive alignment via modality experts closes the OPT--SAR representation gap, and modality-aware policy optimization (MA-GRPO) directly optimizes box-level localization, using different rewards for OPT and SAR targets to fit their scene characteristics.

\subsubsection{Reference-Guided Grounding Warmup}
The base model is fine-tuned on Ground3-160K with supervised learning, jointly sampling visual, text, and visual+text reference modes. This warmup stage gives the model basic reference-guided grounding capability.

\subsubsection{Contrastive Alignment via Modality Experts}
\label{sec:alignment}
OPT and SAR differ substantially: formed by coherent microwave backscatter with speckle, SAR images occupy a region of feature space far from that of optical imagery. Since the warmup stage never explicitly aligns the two modalities, grounding weakens whenever the reference and target modalities differ. This stage therefore aligns the two representations with a contrastive objective, and mitigates the conflicting gradients with modality experts~\cite{pan2023prior,pan2023reducing,11688105,10507076}.

\noindent \textbf{Contrastive Alignment.}
We collect over 64K co-registered OPT--SAR image pairs from public datasets (M4-SAR~\cite{wang2026m4sar}, OpenEarthMap-SAR~\cite{xia2025openearthmapsar}, SpaceNet~6~\cite{shermeyer2020spacenet6}, and SpaceNet~9~\cite{hansch2024spacenet9}). We adapt the three-level cross-granularity contrastive loss~\cite{yang2026mars} to OPT--SAR alignment: for each paired batch we extract patch-level and global features from the visual encoder, apply $\ell_2$ normalization, and compute three complementary InfoNCE terms under a shared temperature, each weighted by a coefficient:
\begin{equation}
  \mathcal{L}_{\mathrm{align}} = \lambda_1\mathcal{L}_{\mathrm{global}} + \lambda_2\mathcal{L}_{\mathrm{patch}} + \lambda_3\mathcal{L}_{\mathrm{cross}},
\end{equation}
where $\mathcal{L}_{\mathrm{global}}$ aligns image-level features, $\mathcal{L}_{\mathrm{patch}}$ aligns corresponding spatial patch positions, and $\mathcal{L}_{\mathrm{cross}}$ aligns each patch against the other modality's global descriptor, all with in-batch negatives. Two designs tailor this objective to grounding: optical features \yrq{are stop-gradient targets, so the loss pulls SAR toward them, while they change only indirectly via shared layers}; and alignment micro-batches are interleaved with supervised grounding micro-batches, preserving grounding capability throughout.

\noindent \textbf{Modality Experts.}
The alignment and grounding objectives drive the shared encoder in conflicting directions. To reduce this interference, we equip selected visual-encoder sub-blocks with a pair of modality-expert FFNs, keeping all other parameters shared. The warmup-stage FFN is retained as the OPT expert and copied once to initialize the SAR expert:
\begin{equation}
  \mathrm{FFN}_{m} =
  \begin{cases}
    \mathrm{FFN}_{\mathrm{OPT}}, & m=\mathrm{OPT},\\
    \mathrm{FFN}_{\mathrm{SAR}}, & m=\mathrm{SAR},
  \end{cases}
\end{equation}
where the modality tag $m$ selects the corresponding expert during training and inference, adding dedicated OPT/SAR capacity while preserving the shared representation.

\begin{table*}[t]
\centering
\small
\setlength{\tabcolsep}{1.8pt}
\renewcommand{\arraystretch}{1.15}
\begin{tabular}{l c c c c c c c c c c c}
&
& \multicolumn{7}{c}{\textbf{Visual Reference}}
& \multicolumn{3}{c}{\textbf{Text Reference}} \\
\cmidrule(lr){3-9}
\cmidrule(lr){10-12}

\textbf{Model}
& \textbf{Params}
& \multicolumn{3}{c}{\textbf{OPT\refto{}OPT}}
& \textbf{OPT\refto{}SAR}
& \textbf{SAR\refto{}OPT}
& \textbf{SAR\refto{}SAR}
& \multirow{2}{*}{\textbf{Overall}}
& \textbf{TEXT\refto{}OPT}
& \textbf{TEXT\refto{}SAR}
& \multirow{2}{*}{\textbf{Overall}}\\
\cmidrule(lr){3-5}
\cmidrule(lr){6-6}
\cmidrule(lr){7-7}
\cmidrule(lr){8-8}
\cmidrule(lr){10-10}
\cmidrule(lr){11-11}

&
& \shortstack{\textit{Within-}\\\textit{dataset}}
& \shortstack{\textit{Cross-}\\\textit{dataset}}
& \textit{Overall}
& \shortstack{\textit{Cross-}\\\textit{modal}}
& \shortstack{\textit{Cross-}\\\textit{modal}}
& \textit{Mixed}
&
& \shortstack{\textit{Cross-}\\\textit{modal}}
& \shortstack{\textit{Cross-}\\\textit{modal}}
&  \\
\midrule
\multicolumn{12}{l}{\texttt{MLLM for Zero-Shot~(IoU=0.25)}} \\
Qwen3-VL-32B             & 32B & 18.2 & 10.9 & \cellcolor{overallcolor}17.3 & 0.1 & 1.9 & 0.1 & \cellcolor{overallcolor}16.7 & 12.3 & 0.0 & \cellcolor{overallcolor}9.1 \\
InternVL3-78B            & 78B  & 5.0 & 3.4 & \cellcolor{overallcolor}4.4 & 0.3 & 3.1 & 0.4 & \cellcolor{overallcolor}4.4 & 7.1 & 1.1 & \cellcolor{overallcolor}5.5 \\
\midrule
\multicolumn{12}{l}{\texttt{Trained Models~(IoU=0.5)}} \\
GeoChat         & 7B  & 12.6 & 7.4 & \cellcolor{overallcolor}12.0 & 7.0 & 4.4 & 14.6 & \cellcolor{overallcolor}12.6 & 6.8 & 21.5 & \cellcolor{overallcolor}11.3 \\
VHM              & 7B  & 32.9 & 11.2 & \cellcolor{overallcolor}30.2 & 29.2 & 2.6 & 35.5 & \cellcolor{overallcolor}30.4 & 5.4 & 27.5 & \cellcolor{overallcolor}8.6 \\
EarthDial  & 4B  & 32.4 & 19.2 & \cellcolor{overallcolor}32.0 & 22.0 & 7.7 & 24.3 & \cellcolor{overallcolor}32.5 & 7.9 & 26.5 & \cellcolor{overallcolor}11.1 \\
Qwen2.5-VL-3B         & 3B  & 53.4 & 41.7 & \cellcolor{overallcolor}51.4 & 24.5 & 37.4 & 55.3 & \cellcolor{overallcolor}52.2 & 43.1 & 57.6 & \cellcolor{overallcolor}44.5 \\
Qwen3-VL-2B         & 2B  & 32.4 & 31.0 & \cellcolor{overallcolor}33.9 & 36.6 & 16.4 & 30.9 & \cellcolor{overallcolor}34.3 & 24.9 & 39.1 & \cellcolor{overallcolor}25.8 \\
InternVL3.5-2B         & 2B  & 55.7 & 48.7 & \cellcolor{overallcolor}55.9 & 73.1 & 35.8 & 63.5 & \cellcolor{overallcolor}57.6 & 33.1 & 64.3 & \cellcolor{overallcolor}38.7 \\
Florence-2-large & 0.78B  & 69.3 & 50.3 & \cellcolor{overallcolor}66.4 & 82.1 & 56.7 & 77.8 & \cellcolor{overallcolor}67.6 & 65.3 & 78.1 & \cellcolor{overallcolor}66.1 \\
\textbf{Ground3 (Ours)} & 0.85B  & \textbf{76.8} & \textbf{56.6} & \cellcolor{overallcolor}\textbf{75.7} & \textbf{82.3} & \textbf{75.2} & \textbf{82.6} & \cellcolor{overallcolor}\textbf{76.9} & \textbf{74.6} & \textbf{82.5} & \cellcolor{overallcolor}\textbf{75.6} \\
\bottomrule
\end{tabular}
\caption{F1-score (\%) on Ground3-Bench under visual and text references for two groups of models: (1) zero-shot MLLMs, evaluated at IoU = 0.25 to avoid floor effects, and (2) models trained on Ground3-160K (all fine-tuned from pretrained checkpoints), evaluated at IoU = 0.5. Within-/Cross-dataset indicate whether the reference and target images share the same optical source dataset; Cross-modal pairs different reference and target modalities; Mixed marks SAR→SAR, as SARDet-100K blends multiple SAR sources. Best per column in \textbf{bold}.}
\label{tab:unified_summary}
\end{table*}

\begin{figure}[t]
    \centering
    \includegraphics[width=1\linewidth]{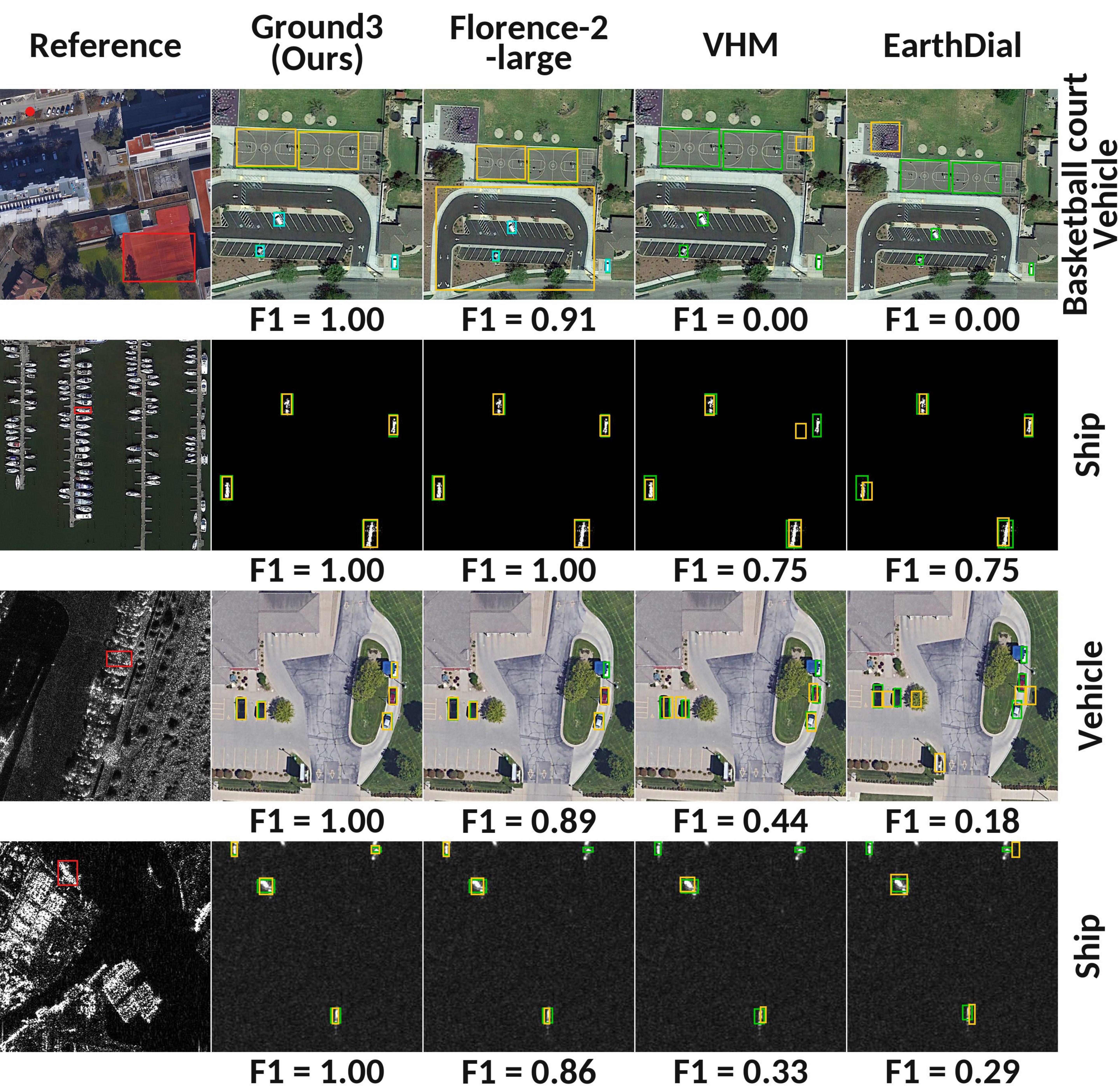}
    \caption{\textbf{Qualitative comparison with fine-tuned models.} First column: reference image, with reference object highlighted in red; remaining columns: predictions from each model. Green: ground truth; yellow/cyan: predictions (distinct colors per category in multi-category examples), with per-example F1 (IoU\,=\,0.5) below.}
    \label{fig:qualitative1}
\end{figure}

\subsubsection{Modality-Aware Policy Optimization}
\label{sec:grpo}
The first two stages equip Ground3 with reference-guided grounding capability and better-aligned OPT--SAR representations, but box-level localization is still supervised only indirectly through token-level cross-entropy. We therefore adapt GRPO~\cite{shao2024deepseekmath} with our proposed modality-aware reward, which applies different reward functions to OPT and SAR targets, yielding \textbf{MA-GRPO}.

\noindent \textbf{Modality-Aware Rewards.}
Given predicted boxes $\hat{\mathcal{B}}=\{\hat{b}_p\}_{p=1}^{m}$ and ground-truth boxes $\mathcal{B}^*=\{b^*_q\}_{q=1}^n$, boxes are greedily matched in descending score order, with each ground-truth box used at most once. Let $s_{pq}$ be the match score and $\mathcal{M}$ the match set. The soft-F1 reward induced by a given match-score definition is:
\begin{equation}
  P=\frac{\sum_{(p,q)\in\mathcal{M}}s_{pq}}{m},\qquad
  R=\frac{\sum_{(p,q)\in\mathcal{M}}s_{pq}}{n},
\label{eq:softf1}
\end{equation}
\begin{equation}
  F_1(s)=\frac{2PR}{P+R+\varepsilon}.
\end{equation}
where $\varepsilon$ is a small constant that guards against division by zero. OPT scenes usually offer clearer targets whose predictions overlap the ground truth, so the match score is simply the standard IoU, giving $r_{\mathrm{OPT}}=F_1(s^{\mathrm{OPT}})$ with $s^{\mathrm{OPT}}_{pq}=\mathrm{IoU}(\hat{b}_p,b^*_q)$. For SAR targets, small, sparse, and low-contrast objects under speckle noise often lead to non-overlapping predictions. When all rollouts in a group receive zero IoU rewards, the group-normalized advantages vanish, leaving GRPO with no effective gradient. We therefore use a center-distance-aware DIoU score, which remains informative even without box overlap, and rescale it to $[0,1]$:
\begin{equation}
  s^{\mathrm{SAR}}_{pq}
  =\frac{\mathrm{DIoU}(\hat{b}_p,b^*_q)+1}{2},\;\;
  \mathrm{DIoU}
  =\mathrm{IoU}
  -\frac{\lVert c_{\hat{b}}-c_{b^*}\rVert_2^2}{d^2},
\label{eq:diou}
\end{equation}
where $c_{\hat{b}}$ and $c_{b^*}$ are the box centers, $d$ is the diagonal of their smallest enclosing box, and
$r_{\mathrm{SAR}}=F_1(s^{\mathrm{SAR}})$. The two rewards are not summed; each rollout is scored by $r_{\mathrm{OPT}}$ or $r_{\mathrm{SAR}}$ according to its target modality. We restrict DIoU to SAR targets because, for OPT samples with reliable overlap, the IoU-based reward already matches the IoU-thresholded evaluation protocol, and a center-distance term \yrq{is less needed}.

\noindent \textbf{Policy Optimization.}
For each query, we sample $G$ rollouts, score each with the modality-aware reward above, and update the policy with the standard GRPO objective.

\subsection{Reference Token Compression}
\label{sec:compression}
Visual reference-guided grounding is token-hungry at inference: the LLM receives two high-resolution remote-sensing images, and most reference-image tokens are uninformative background. Rather than applying generic token compression, we exploit this task structure. Since only the prompted object's appearance matters, we discard redundant background tokens in the reference sequence and keep the target sequence intact. We use the target global token $\bar{\mathbf{t}}$ as the anchor and retain the $K$ reference spatial tokens $\mathbf{r}_i$ with the lowest cosine similarity:
\begin{equation}
\mathcal{S}_K
=\left\{\mathbf{r}_k \;\middle|\;
k\in\operatorname*{arg\,bottomK}_{i}\cos(\mathbf{r}_i\bar{\mathbf{t}})\right\}
\label{eq:token_selection}
\end{equation}
Low-similarity tokens are less redundant with the global visual context and more likely to preserve discriminative reference cues. Comparing reference tokens against a \emph{target-image} anchor remains valid even when the two images come from different sensors, because the contrastive alignment stage has already placed OPT and SAR tokens in a shared feature space; the compression builds on the alignment stage. Alternative anchor choices and a visualization of the retained tokens are provided in the Appendix. Compression is applied only at inference and introduces no learnable parameters.

\section{Experiments}
\label{sec:results}
\noindent \textbf{Implementation Details.}
Our implementation is based on prior work~\cite{xiao2024florence,li2025lmmrotate}. The base model is initialized from Florence-2-large pretrained weights \yrqf{(0.78B parameters; 0.85B after Stage~2 adds modality experts)}. All stages use AdamW with an effective batch size of 32. Full per-stage hyperparameters are in the Appendix.

\begin{figure}[t]
    \centering
    \includegraphics[width=1\linewidth]{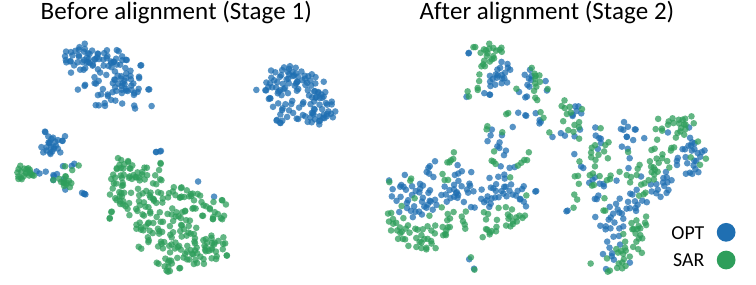}
    \caption{\textbf{Effect of Stage 2 contrastive alignment.} t-SNE of global visual-encoder features on co-registered OPT--SAR pairs, before (left) and after (right) the contrastive alignment stage, colored by modality.}
    \label{fig:alignment_feature_vis}
\end{figure}


\begin{table}[t]
\centering
\small
\setlength{\tabcolsep}{3.5pt}
\renewcommand{\arraystretch}{1.15}
\begin{tabular}{c c *{3}{>{\centering\arraybackslash}p{2.6em}} c c}
\multicolumn{2}{c}{\textbf{Stage 2: Alignment}}
& \multicolumn{3}{c}{\textbf{Stage 3: GRPO Reward}}
& \multicolumn{2}{c}{\textbf{Overall $F_1$}} \\
\cmidrule(lr){1-2}\cmidrule(lr){3-5}\cmidrule(lr){6-7}
\textbf{InfoNCE}
& \shortstack{\textbf{Modality}\\\textbf{FFN}}
& \textbf{IoU} & \textbf{DIoU} & \textbf{MA}
& \textbf{Visual} & \textbf{Text} \\
\midrule
-- & -- & -- & -- & -- & 67.6 & 66.1 \\
$\checkmark$ & -- & -- & -- & -- & 71.2 & 65.9 \\
-- & $\checkmark$ & -- & -- & -- & 68.6 & 58.2 \\
$\checkmark$ & $\checkmark$ & -- & -- & -- & 73.6 & 66.2 \\
$\checkmark$ & $\checkmark$ & $\checkmark$ & -- & -- & 76.3 & 75.0 \\
$\checkmark$ & $\checkmark$ & -- & $\checkmark$ & -- & \underline{76.5} & \textbf{76.0} \\
$\checkmark$ & $\checkmark$ & -- & -- & $\checkmark$ & \textbf{76.9} & \underline{75.6} \\
\bottomrule
\end{tabular}
\caption{
\textbf{Ablation of Stage-2 contrastive alignment and Stage-3 policy-optimization designs.} F1-score (\%); all variants share the same Stage-1 warmup checkpoint. IoU, DIoU, MA denote how the match score $s$ in the soft-$F_1$ reward is computed during GRPO (Sec.~\ref{sec:grpo}). Best per column is \textbf{bold}; second-best is \underline{underlined}.
}
\label{tab:training_strategy}
\end{table}

\noindent \textbf{Evaluation Metrics.}
We report F1-score. Precision and recall are first computed per category from the pooled predictions, then macro-averaged across categories. Aggregated columns (e.g., Overall) macro-average over the corresponding merged category set rather than weighting the sub-scores, so an aggregated value need not fall between its constituent sub-scores. Unless otherwise specified, we adopt \textit{single-class} inference with bounding-box visual prompt as the default setting, since most samples involve a single category and this provides a more standardized comparison across models. Additional protocols, including multi-threshold F1 and mAP-style evaluation, are in the Appendix.

\subsection{Main Results}

Table~\ref{tab:unified_summary} summarizes the results on Ground3-Bench. Under the zero-shot setting (IoU=0.25), existing MLLMs, ranging up to 78B parameters (Qwen3-VL-32B, InternVL3-78B), achieve at most 16.7\% and 9.1\% overall F1 on visual and text reference, respectively, with SAR-involved subsets near zero. This indicates that existing general-purpose MLLMs have limited localization ability in remote-sensing imagery, especially SAR scenes, and lack the ability to perform visual reference-guided grounding.

In the trained-model block (IoU=0.5), fine-tuned comparison models improve substantially, confirming that task-specific training on Ground3-160K is essential. Ground3 nevertheless delivers the strongest overall performance among all baselines. At a comparable model scale (0.85B vs.\ 0.78B parameters), \textbf{Ground3} achieves 76.9\% visual-reference and 75.6\% text-reference overall F1, outperforming fine-tuned Florence-2-large by 9.3 and 9.5 points, respectively, and ranking first in all seven reported results. The largest gain occurs on SAR\refto{}OPT, where Ground3 reaches 75.2\%, exceeding fine-tuned Florence-2-large by 18.5 points and \yrq{indicating} stronger SAR-to-OPT transfer \yrq{on the SARDet-100K sources}. Figure~\ref{fig:qualitative1} further provides qualitative evidence for these gains, where Ground3 yields tighter localization and fewer missed detections than representative fine-tuned baselines; more qualitative comparisons are in the Appendix.

\begin{figure}[t]
\centering
\includegraphics[width=\linewidth]{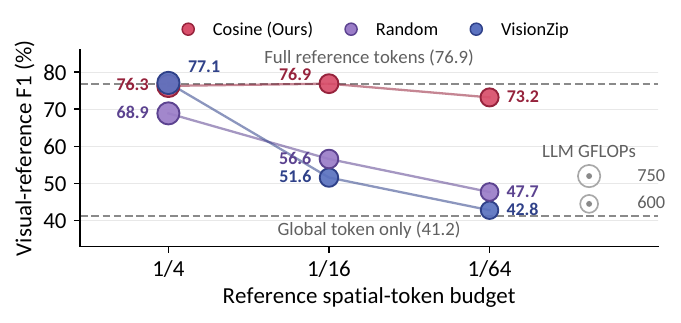}
\caption{
\textbf{Effect of training-free reference token compression.} Visual-reference overall F1 under different retained spatial-token budgets and selection strategies; circle size denotes LLM GFLOPs. Dashed lines denote retaining all reference tokens (Full) or only the global token (Global).
}
\label{fig:compression_tradeoff}
\end{figure}

\subsection{Ablation Studies}

\noindent \textbf{Effect of Contrastive Alignment via Modality Experts.} Table~\ref{tab:training_strategy} decomposes the alignment stage in the rows without GRPO. All variants share the same warmup checkpoint. Running alignment \emph{without} ModalityFFN experts raises visual overall F1 from 67.6\% to 71.2\%, confirming that OPT--SAR paired training with InfoNCE helps, but text overall drops to 65.9\%, because in a fully shared representation the alignment objective interferes with supervised grounding. Modality experts are designed to reduce this interference by letting OPT and SAR use separate FFN channels, so the alignment and grounding objectives no longer have to update the same shared parameters in conflicting directions. Used \emph{without} the alignment objective, however, the two experts have no signal to keep them consistent: splitting OPT and SAR into separate channels simply fragments the shared representation, hurting text reference sharply (58.2\%) while leaving visual reference roughly unchanged (68.6\%). Combining both lets InfoNCE align OPT and SAR within their own expert channels, avoiding the earlier conflict with grounding updates on the same parameters, yielding the best pre-GRPO model (73.6\% visual overall) and recovering text overall to 66.2\%, confirming that the modality-expert FFNs and alignment are synergistic rather than redundant. \yrqf{Figure}~\ref{fig:alignment_feature_vis} visualizes this effect directly.

\noindent \textbf{Effect of MA-GRPO.} Table~\ref{tab:training_strategy} reports GRPO variants trained from the aligned ModalityFFN checkpoint. All three reward geometries substantially improve both references, showing that box-level policy optimization effectively complements representation alignment. \yrq{The modality-aware reward gives the best visual overall score (76.9\%) at a small cost in text (75.6\% vs.\ 76.0\% for uniform DIoU), and we adopt it} as Ground3's final configuration given our focus on visual reference-guided grounding.

\noindent \textbf{Effect of Reference Token Compression.}
Figure~\ref{fig:compression_tradeoff} shows that cosine selection is substantially more robust than random selection and VisionZip~\cite{yang2025visionzip} under compact token budgets: at $1/64$, cosine achieves 73.2 overall F1, versus 47.7 (random) and 42.8 (VisionZip). Retaining $1/16$ of reference spatial tokens yields 76.9 overall F1, matching the full-token result at the reported precision, while reducing LLM GFLOPs from 1231.60 to 635.89 (48.4\%; see Appendix). 

\section{Conclusions}
\label{sec:conclusion}
In this work, we propose \textbf{Multimodal Reference-Guided Grounding} with \textbf{Ground3-Bench}, \textbf{Ground3-160K}, and \textbf{Ground3}, a three-stage model (grounding warmup, contrastive alignment via modality experts, and MA-GRPO) that substantially outperforms all fine-tuned baselines on Ground3-Bench, exceeding the strongest fine-tuned baseline by 9.3/9.5 points overall under visual/text references, matches the full-token F1 with $1/16$ of the reference spatial tokens via cosine-based Reference Token Compression, and cuts LLM GFLOPs by 48.4\%. One limitation is that all SAR imagery derives from SARDet-100K, leaving transfer to other sensors and bands for future work.

\section*{Acknowledgments}
\yrqf{This work has been funded by the National Natural Science Foundation of China under Grant 62301063.}

\bibliography{aaai2027}

@String(CVPR  = {CVPR})

@String(AAAI = {AAAI})

@String(CVPRW= {CVPRW})

@misc{bai2025qwen2.5vl,
  title={Qwen2.5-VL Technical Report},
  author={Bai, Shuai and Chen, Keqin and Liu, Xuejing and Wang, Jialin and Ge, Wenbin and Song, Sibo and Dang, Kai and Wang, Peng and Wang, Shijie and Tang, Jun and others},
  year={2025},
  eprint={2502.13923},
  archivePrefix={arXiv},
  primaryClass={cs.CV}
}

@misc{bai2025qwen3vl,
       author = {Bai, Shuai and Cai, Yuxuan and Chen, Ruizhe and Chen, Keqin and Chen, Xionghui and Cheng, Zesen and Deng, Lianghao and Ding, Wei and Gao, Chang and Ge, Chunjiang and others},
        title = {Qwen3-VL Technical Report},
         year = {2025},
archivePrefix = {arXiv},
       eprint = {2511.21631},
 primaryClass = {cs.CV}
}

@article{bi2025virefsam,
  title={{ViRefSAM}: Visual Reference-Guided Segment Anything Model for Remote Sensing Segmentation},
  author={Bi, Hanbo and Xu, Yulong and Li, Ya and Mao, Yongqiang and Tong, Boyuan and Li, Chongyang and Lang, Chunbo and Diao, Wenhui and Wang, Hongqi and Feng, Yingchao and others},
  journal={IEEE Transactions on Geoscience and Remote Sensing},
  volume={64},
  pages={1--20},
  year={2026},
  doi={10.1109/TGRS.2026.3659897}
}

@misc{chen2021pix2seq,
  title={Pix2seq: A language modeling framework for object detection},
  author={Chen, Ting and Saxena, Saurabh and Li, Lala and Fleet, David J and Hinton, Geoffrey},
  year={2021},
  eprint={2109.10852},
  archivePrefix={arXiv},
  primaryClass={cs.CV}
}

@misc{chen2023shikra,
  title={Shikra: Unleashing multimodal llm's referential dialogue magic},
  author={Chen, Keqin and Zhang, Zhao and Zeng, Weili and Zhang, Richong and Zhu, Feng and Zhao, Rui},
  year={2023},
  eprint={2306.15195},
  archivePrefix={arXiv},
  primaryClass={cs.CV}
}

@article{cheng2014nwpu,
title = {Multi-class geospatial object detection and geographic image classification based on collection of part detectors},
journal = {ISPRS Journal of Photogrammetry and Remote Sensing},
volume = {98},
pages = {119-132},
year = {2014},
issn = {0924-2716},
doi = {https://doi.org/10.1016/j.isprsjprs.2014.10.002},
url = {https://www.sciencedirect.com/science/article/pii/S0924271614002524},
author = {Gong Cheng and Junwei Han and Peicheng Zhou and Lei Guo},
}

@ARTICLE{cheng2023soda,
  author={Cheng, Gong and Yuan, Xiang and Yao, Xiwen and Yan, Kebing and Zeng, Qinghua and Xie, Xingxing and Han, Junwei},
  journal={IEEE Transactions on Pattern Analysis and Machine Intelligence}, 
  title={Towards Large-Scale Small Object Detection: Survey and Benchmarks}, 
  year={2023},
  volume={45},
  number={11},
  pages={13467-13488},
  doi={10.1109/TPAMI.2023.3290594}}

@inproceedings{ding2022davit,
  title={Davit: Dual attention vision transformers},
  author={Ding, Mingyu and Xiao, Bin and Codella, Noel and Luo, Ping and Wang, Jingdong and Yuan, Lu},
  booktitle={European conference on computer vision},
  pages={74--92},
  year={2022},
  organization={Springer}
}

@inproceedings{gu2021open,
  title={Open-vocabulary object detection via vision and language knowledge distillation},
  author={Gu, Xiuye and Lin, Tsung-Yi and Kuo, Weicheng and Cui, Yin},
  booktitle={International Conference on Learning Representations},
  year={2022}
}

@inproceedings{hansch2024spacenet9,
  title={Introducing SpaceNet 9 -- Cross-Modal Satellite Imagery Registration for Natural Disaster Responses},
  author={H{\"a}nsch, Ronny and Arndt, Jacob and Ambrozio Dias, Philipe and Potnis, Abhishek and Lunga, Dalton and Petrie, Desiree and Bacastow, Todd},
  booktitle={IGARSS 2024 -- IEEE International Geoscience and Remote Sensing Symposium},
  pages={234--238},
  year={2024}
}

@ARTICLE{hu2025efficient,
  author={Hu, Zibo and Gao, Kun and Zhang, Xiaodian and Yang, Zhijia and Cai, Mingfeng and Zhu, Zhenyu and Li, Wei},
  journal={IEEE Transactions on Geoscience and Remote Sensing}, 
  title={Efficient Grounding DINO: Efficient Cross-Modality Fusion and Efficient Label Assignment for Visual Grounding in Remote Sensing}, 
  year={2025},
  volume={63},
  number={},
  pages={1-14},
  doi={10.1109/TGRS.2025.3536015}
}

@inproceedings{kuckreja2024geochat,
  title={Geochat: Grounded large vision-language model for remote sensing},
  author={Kuckreja, Kartik and Danish, Muhammad Sohail and Naseer, Muzammal and Das, Abhijit and Khan, Salman and Khan, Fahad Shahbaz},
  booktitle={Proceedings of the IEEE/CVF Conference on Computer Vision and Pattern Recognition},
  pages={27831--27840},
  year={2024}
}

@ARTICLE{lan2024lqvg,
  author={Lan, Meng and Rong, Fu and Jiao, Hongzan and Gao, Zhi and Zhang, Lefei},
  journal={IEEE Transactions on Geoscience and Remote Sensing}, 
  title={Language Query-Based Transformer With Multiscale Cross-Modal Alignment for Visual Grounding on Remote Sensing Images}, 
  year={2024},
  volume={62},
  number={},
  pages={1-13},
  doi={10.1109/TGRS.2024.3407598}
}

@article{li2019dior,
title = {Object detection in optical remote sensing images: A survey and a new benchmark},
journal = {ISPRS Journal of Photogrammetry and Remote Sensing},
volume = {159},
pages = {296-307},
year = {2020},
issn = {0924-2716},
doi = {https://doi.org/10.1016/j.isprsjprs.2019.11.023},
url = {https://www.sciencedirect.com/science/article/pii/S0924271619302825},
author = {Ke Li and Gang Wan and Gong Cheng and Liqiu Meng and Junwei Han},
}

@InProceedings{li2022glip,
    author={Li, Liunian Harold and Zhang, Pengchuan and Zhang, Haotian and Yang, Jianwei and Li, Chunyuan and Zhong, Yiwu and Wang, Lijuan and Yuan, Lu and Zhang, Lei and Hwang, Jenq-Neng and others},
    title     = {Grounded Language-Image Pre-Training},
    booktitle = {Proceedings of the IEEE/CVF Conference on Computer Vision and Pattern Recognition (CVPR)},
    month     = {June},
    year      = {2022},
    pages     = {10965-10975}
}

@ARTICLE{li2024lpva,
  author={Li, Ke and Wang, Di and Xu, Haojie and Zhong, Haodi and Wang, Cong},
  journal={IEEE Transactions on Geoscience and Remote Sensing}, 
  title={Language-Guided Progressive Attention for Visual Grounding in Remote Sensing Images}, 
  year={2024},
  volume={62},
  number={},
  pages={1-13},
  doi={10.1109/TGRS.2024.3423663}
}

@inproceedings{li2024sardet,
 author={Li, Yuxuan and Li, Xiang and Li, Weijie and Hou, Qibin and Liu, Li and Cheng, Ming-Ming and Yang, Jian},
 booktitle = {Advances in Neural Information Processing Systems},
 doi = {10.52202/079017-4079},
 editor = {A. Globerson and L. Mackey and D. Belgrave and A. Fan and U. Paquet and J. Tomczak and C. Zhang},
 pages = {128430--128461},
 publisher = {Curran Associates, Inc.},
 title = {SARDet-100K: Towards Open-Source Benchmark and ToolKit for Large-Scale SAR Object Detection},
 url = {https://proceedings.neurips.cc/paper_files/paper/2024/file/e7eb8128eb26eafbe901348df1dbacdc-Paper-Conference.pdf},
 volume = {37},
 year = {2024}
}

@INPROCEEDINGS{li2025lmmrotate,
  author={Li, Qingyun and He, Xin and Shu, Xinya and Yu, Yi and Chen, Dong and Chen, Yushi and Yang, Xue},
  booktitle={IGARSS 2025 - 2025 IEEE International Geoscience and Remote Sensing Symposium}, 
  title={A Simple Aerial Detection Baseline of Multimodal Language Models}, 
  year={2025},
  pages={6833-6837},
  doi={10.1109/IGARSS55030.2025.11242725}
}

@article{li2026phrase,
  title={Phrase Grounding-Based Style Transfer for Single-Domain Generalized Object Detection},
  author={Li, Hao and Wang, Wei and Wang, Cong and Wang, Mengzhu and Zhang, Xiang and Lan, Long and Liu, Xinwang and Li, Kenli and Cao, Xiaochun},
  journal={IEEE Transactions on Circuits and Systems for Video Technology},
  volume={36},
  number={1},
  pages={106--118},
  year={2026},
  doi={10.1109/TCSVT.2025.3596089},
  publisher={IEEE}
}

@inproceedings{li2025semantic,
  title={Semantic-Aware Ship Detection with Vision-Language Integration},
  author={Li, Jiahao and Pan, Jiancheng and Sun, Yuze and Huang, Xiaomeng},
  booktitle={IGARSS 2025-2025 IEEE International Geoscience and Remote Sensing Symposium},
  pages={6903--6907},
  year={2025},
  organization={IEEE}
}

@ARTICLE{li2026rscovlm,
  author={Li, Qingyun and Ma, Shuran and Luo, Junwei and Yu, Yi and Zhou, Yue and Wang, Fengxiang and Lu, Xudong and Wang, Xiaoxing and He, Xin and Chen, Yushi and others},
  title={Co-Training Vision-Language Models for Remote Sensing Multi-Task Learning},
  journal={Remote Sensing},
  volume={18},
  year={2026},
  number={2},
  eid={222},
  url={https://www.mdpi.com/2072-4292/18/2/222},
  issn={2072-4292},
  doi={10.3390/rs18020222}
}

@inproceedings{liu2024grounding,
  title={Grounding dino: Marrying dino with grounded pre-training for open-set object detection},
  author={Liu, Shilong and Zeng, Zhaoyang and Ren, Tianhe and Li, Feng and Zhang, Hao and Yang, Jie and Jiang, Qing and Li, Chunyuan and Yang, Jianwei and Su, Hang and others},
  booktitle={European Conference on Computer Vision},
  pages={38--55},
  year={2024},
  organization={Springer}
}

@inproceedings{pan2025enhance,
  title={Enhance then search: An augmentation-search strategy with foundation models for cross-domain few-shot object detection},
  author={Pan, Jiancheng and Liu, Yanxing and He, Xiao and Peng, Long and Li, Jiahao and Sun, Yuze and Huang, Xiaomeng},
  booktitle={Proceedings of the IEEE/CVF Conference on Computer Vision and Pattern Recognition Workshops},
  pages={1548--1556},
  year={2025}
}

@inproceedings{pan2025locate,
  title={Locate anything on earth: Advancing open-vocabulary object detection for remote sensing community},
  author={Pan, Jiancheng and Liu, Yanxing and Fu, Yuqian and Ma, Muyuan and Li, Jiahao and Paudel, Danda Pani and Van Gool, Luc and Huang, Xiaomeng},
  booktitle={Proceedings of the AAAI Conference on Artificial Intelligence},
  volume={39},
  pages={6281--6289},
  year={2025}
}

@inproceedings{pang2025vhm,
  title={Vhm: Versatile and honest vision language model for remote sensing image analysis},
  author={Pang, Chao and Weng, Xingxing and Wu, Jiang and Li, Jiayu and Liu, Yi and Sun, Jiaxing and Li, Weijia and Wang, Shuai and Feng, Litong and Xia, Gui-Song and others},
  booktitle={Proceedings of the AAAI Conference on Artificial Intelligence},
  volume={39},
  pages={6381--6388},
  year={2025}
}

@article{pan2026perception,
  title={From Perception to Reasoning in Remote Sensing: A Survey and Outlook},
  author={Pan, Jiancheng and Yao, Liang and Zhang, Zilun and Zheng, Yijie and Li, Jiahao and He, Xiao and Xu, Wenjia and Fu, Yuqian and Liu, Fan and Liu, Zhaojun and others},
  journal={Preprints},
  year={2026},
  publisher={Preprints}
}

@inproceedings{zou2026self,
  title={Self in space: Benchmarking self-awareness and spatial cognition in UAV embodied intelligence},
  author={Zou, Zhishan and Sun, Guoyan and Wei, Zhiwei and Pan, Jiancheng and Li, Yujie and Peng, Mugen and Xu, Wenjia},
  booktitle={Proceedings of the 34th ACM International Conference on Multimedia},
  pages={16450--16459},
  year={2026}
}

@inproceedings{li2026geochrono,
  title={GeoChrono: Benchmarking and rethinking long-term temporal understanding in remote sensing},
  author={Li, Yujie and Pan, Jiancheng and Wei, Zhiwei and Wang, Jiuniu and Peng, Mugen and Xu, Wenjia},
  booktitle={Proceedings of the 34th ACM International Conference on Multimedia},
  pages={5650--5659},
  year={2026}
}

@misc{shao2024deepseekmath,
  title={DeepSeekMath: Pushing the Limits of Mathematical Reasoning in Open Language Models},
  author={Shao, Zhihong and Wang, Peiyi and Zhu, Qihao and Xu, Runxin and Song, Junxiao and Bi, Xiao and Zhang, Haowei and Zhang, Mingchuan and Li, Y.K. and Wu, Y. and others},
  year={2024},
  eprint={2402.03300},
  archivePrefix={arXiv},
  primaryClass={cs.CL}
}

@inproceedings{shermeyer2020spacenet6,
  title={SpaceNet 6: Multi-Sensor All Weather Mapping Dataset},
  author={Shermeyer, Jacob and Hogan, Daniel and Brown, Jason and Van Etten, Adam and Weir, Nicholas and Pacifici, Fabio and H{\"a}nsch, Ronny and Bastidas, Alexei and Soenen, Scott and Bacastow, Todd and Lewis, Ryan},
  booktitle={Proceedings of the IEEE/CVF Conference on Computer Vision and Pattern Recognition Workshops (CVPRW)},
  pages={768--777},
  year={2020}
}

@inproceedings{soni2025earthdial,
  title={Earthdial: Turning multi-sensory earth observations to interactive dialogues},
  author={Soni, Sagar and Dudhane, Akshay and Debary, Hiyam and Fiaz, Mustansar and Munir, Muhammad Akhtar and Danish, Muhammad Sohail and Fraccaro, Paolo and Watson, Campbell D and Klein, Levente J and Khan, Fahad Shahbaz and others},
  booktitle={Proceedings of the Computer Vision and Pattern Recognition Conference},
  pages={14303--14313},
  year={2025}
}

@inproceedings{sun2024vrpsam,
  title={VRP-SAM: SAM with visual reference prompt},
  author={Sun, Yanpeng and Chen, Jiahui and Zhang, Shan and Zhang, Xinyu and Chen, Qiang and Zhang, Gang and Ding, Errui and Wang, Jingdong and Li, Zechao},
  booktitle={Proceedings of the IEEE/CVF Conference on Computer Vision and Pattern Recognition},
  pages={23565--23574},
  year={2024}
}

@inproceedings{wang2025cross,
  title={Cross-modal ship re-identification via optical and SAR imagery: A novel dataset and method},
  author={Wang, Han and Li, Shengyang and Yang, Jian and Liu, Yuxuan and Lv, Yixuan and Zhou, Zhuang},
  booktitle={Proceedings of the IEEE/CVF International Conference on Computer Vision},
  pages={7873--7883},
  year={2025}
}

@inproceedings{wang2026m4sar,
  title={M4-SAR: A Multi-Resolution, Multi-Polarization, Multi-Scene, Multi-Source Dataset and Benchmark for Optical-SAR Object Detection},
  author={Wang, Chao and Lu, Wei and Li, Xiang and Yang, Jian and Luo, Lei},
  booktitle={European Conference on Computer Vision},
  year={2026}
}

@INPROCEEDINGS{xia2018dota,
  author={Xia, Gui-Song and Bai, Xiang and Ding, Jian and Zhu, Zhen and Belongie, Serge and Luo, Jiebo and Datcu, Mihai and Pelillo, Marcello and Zhang, Liangpei},
  booktitle={2018 IEEE/CVF Conference on Computer Vision and Pattern Recognition}, 
  title={DOTA: A Large-Scale Dataset for Object Detection in Aerial Images}, 
  year={2018},
  volume={},
  number={},
  pages={3974-3983},
  doi={10.1109/CVPR.2018.00418}}

@article{xia2025openearthmapsar,
  title={{OpenEarthMap-SAR}: A Benchmark Synthetic Aperture Radar Dataset for Global High-Resolution Land Cover Mapping},
  author={Xia, Junshi and Chen, Hongruixuan and Broni-Bediako, Clifford and Wei, Yimin and Song, Jian and Yokoya, Naoto},
  journal={IEEE Geoscience and Remote Sensing Magazine},
  volume={13},
  number={4},
  pages={476--487},
  year={2025},
  doi={10.1109/MGRS.2025.3599512}
}

@inproceedings{xiao2024florence,
  title={Florence-2: Advancing a unified representation for a variety of vision tasks},
  author={Xiao, Bin and Wu, Haiping and Xu, Weijian and Dai, Xiyang and Hu, Houdong and Lu, Yumao and Zeng, Michael and Liu, Ce and Yuan, Lu},
  booktitle={Proceedings of the IEEE/CVF Conference on Computer Vision and Pattern Recognition},
  pages={4818--4829},
  year={2024}
}

@InProceedings{yang2025visionzip,
    author={Yang, Senqiao and Chen, Yukang and Tian, Zhuotao and Wang, Chengyao and Li, Jingyao and Yu, Bei and Jia, Jiaya},
    title     = {VisionZip: Longer is Better but Not Necessary in Vision Language Models},
    booktitle = {Proceedings of the IEEE/CVF Conference on Computer Vision and Pattern Recognition (CVPR)},
    month     = {June},
    year      = {2025},
    pages     = {19792-19802}
}

@ARTICLE{11688105,
  author={Pan, Jiancheng and Ma, Muyuan and Ma, Qing and Bai, Cong and Chen, Shengyong},
  journal={IEEE Transactions on Geoscience and Remote Sensing}, 
  title={PriorCLIP: Visual-Prior-Guided Vision–Language Model for Remote Sensing Image–Text Retrieval}, 
  year={2026},
  volume={64},
  number={},
  pages={5639516},
  doi={10.1109/TGRS.2026.3732655}}

@ARTICLE{10507076,
  author={Ma, Qing and Pan, Jiancheng and Bai, Cong},
  journal={IEEE Transactions on Geoscience and Remote Sensing}, 
  title={Direction-Oriented Visual–Semantic Embedding Model for Remote Sensing Image–Text Retrieval}, 
  year={2024},
  volume={62},
  number={},
  pages={1-14},
  doi={10.1109/TGRS.2024.3392779}}

@inproceedings{yang2026mars,
  title={MaRS: A Multi-Modality Very-High-Resolution Remote Sensing Foundation Model with Cross-Granularity Meta-Modality Learning},
  author={Ruoyu Yang and Yinhe Liu and Heng Yan and Yiheng Zhou and Yihan Fu and Han Luo and Yanfei Zhong},
  booktitle={Proceedings of the AAAI Conference on Artificial Intelligence},
  volume={40},
  pages={11685--11693},
  year={2026}
}

@article{zhang2025earthmarker,
  title={{EarthMarker}: A visual prompting multi-modal large language model for remote sensing},
  author={Zhang, Wei and Cai, Miaoxin and Zhang, Tong and Zhuang, Yin and Li, Jun and Mao, Xuerui},
  journal={IEEE Transactions on Geoscience and Remote Sensing},
  volume={63},
  eid={5604219},
  year={2025},
  publisher={IEEE},
  doi={10.1109/TGRS.2024.3523505}
}

@inproceedings{zhong2022regionclip,
  title={Regionclip: Region-based language-image pretraining},
  author={Zhong, Yiwu and Yang, Jianwei and Zhang, Pengchuan and Li, Chunyuan and Codella, Noel and Li, Liunian Harold and Zhou, Luowei and Dai, Xiyang and Yuan, Lu and Li, Yin and others},
  booktitle={Proceedings of the IEEE/CVF conference on computer vision and pattern recognition},
  pages={16793--16803},
  year={2022}
}

@misc{zhu2025internvl3,
  title={Internvl3: Exploring advanced training and test-time recipes for open-source multimodal models},
  author={Zhu, Jinguo and Wang, Weiyun and Chen, Zhe and Liu, Zhaoyang and Ye, Shenglong and Gu, Lixin and Tian, Hao and Duan, Yuchen and Su, Weijie and Shao, Jie and others},
  year={2025},
  eprint={2504.10479},
  archivePrefix={arXiv},
  primaryClass={cs.CV}
}

@misc{wang2025internvl35,
  title={InternVL3.5: Advancing Open-Source Multimodal Models in Versatility, Reasoning, and Efficiency},
  author={Wang, Weiyun and Gao, Zhangwei and Gu, Lixin and Pu, Hengjun and Cui, Long and Wei, Xingguang and Liu, Zhaoyang and Jing, Linglin and Ye, Shenglong and Shao, Jie and others},
  year={2025},
  eprint={2508.18265},
  archivePrefix={arXiv},
  primaryClass={cs.CV}
}

@ARTICLE{zou2018levir,
  author={Zou, Zhengxia and Shi, Zhenwei},
  journal={IEEE Transactions on Image Processing}, 
  title={Random Access Memories: A New Paradigm for Target Detection in High Resolution Aerial Remote Sensing Images}, 
  year={2018},
  volume={27},
  number={3},
  pages={1100-1111},
  doi={10.1109/TIP.2017.2773199}}

@inproceedings{pan2026v,
  title={{V$^2$-SAM}: Marrying SAM2 with Multi-Prompt Experts for Cross-View Object Correspondence},
  author={Pan, Jiancheng and Wang, Runze and Qian, Tianwen and Mahdi, Mohammad and Fu, Yanwei and Xue, Xiangyang and Huang, Xiaomeng and Van Gool, Luc and Paudel, Danda Pani and Fu, Yuqian},
  booktitle={Proceedings of the IEEE/CVF Conference on Computer Vision and Pattern Recognition},
  pages={16910--16919},
  year={2026}
}

@inproceedings{jiang2024trex2,
  title={T-Rex2: Towards Generic Object Detection via Text-Visual Prompt Synergy},
  author={Jiang, Qing and Li, Feng and Zeng, Zhaoyang and Ren, Tianhe and Liu, Shilong and Zhang, Lei},
  booktitle={European Conference on Computer Vision},
  pages={38--57},
  year={2024}
}

@inproceedings{pan2023prior,
  title={A prior instruction representation framework for remote sensing image-text retrieval},
  author={Pan, Jiancheng and Ma, Qing and Bai, Cong},
  booktitle={Proceedings of the 31st ACM International Conference on Multimedia},
  pages={611--620},
  year={2023}
}

@inproceedings{pan2023reducing,
  title={Reducing semantic confusion: Scene-aware aggregation network for remote sensing cross-modal retrieval},
  author={Pan, Jiancheng and Ma, Qing and Bai, Cong},
  booktitle={Proceedings of the 2023 ACM International Conference on Multimedia Retrieval},
  pages={398--406},
  year={2023}
}

@inproceedings{zhan2025griffonv2,
  title={Griffon v2: Advancing Multimodal Perception with High-Resolution Scaling and Visual-Language Co-Referring},
  author={Zhan, Yufei and Zheng, Shurong and Zhu, Yousong and Zhao, Hongyin and Yang, Fan and Tang, Ming and Wang, Jinqiao},
  booktitle={Proceedings of the IEEE/CVF International Conference on Computer Vision},
  pages={22947--22957},
  year={2025}
}

@inproceedings{zhang2022sar2opt,
  title={SAR-to-Optical Image Translation via Neural Partial Differential Equations},
  author={Zhang, Mingjin and He, Chengyu and Zhang, Jing and Yang, Yuxiang and Peng, Xiaoqi and Guo, Jie},
  booktitle={Proceedings of the Thirty-First International Joint Conference on Artificial Intelligence},
  pages={1644--1650},
  year={2022}
}

@article{zhan2023rsvg,
  title={RSVG: Exploring Data and Models for Visual Grounding on Remote Sensing Data},
  author={Zhan, Yang and Xiong, Zhitong and Yuan, Yuan},
  journal={IEEE Transactions on Geoscience and Remote Sensing},
  volume={61},
  pages={1--13},
  year={2023}
}

@article{zhang2025earthgptx,
  title={{EarthGPT-X}: A Spatial {MLLM} for Multilevel Multisource Remote Sensing Imagery Understanding With Visual Prompting},
  author={Zhang, Wei and Cai, Miaoxin and Ning, Yaqian and Zhang, Tong and Zhuang, Yin and Lu, Shijian and Chen, He and Li, Jun and Mao, Xuerui},
  journal={IEEE Transactions on Geoscience and Remote Sensing},
  volume={63},
  pages={1--21},
  year={2025},
  doi={10.1109/TGRS.2025.3626941}
}

@article{yang2026rsmpod,
  title={Beyond Open Vocabulary: Multimodal Prompting for Object Detection in Remote Sensing Images},
  author={Yang, Shuai and Huang, Ziyue and Chen, Jiaxin and Liu, Qingjie and Wang, Yunhong},
  journal={arXiv preprint arXiv:2602.01954},
  year={2026}
}

@inproceedings{huang2025openrsd,
  title={{OpenRSD}: Towards Open-prompts for Object Detection in Remote Sensing Images},
  author={Huang, Ziyue and Feng, Yongchao and Liu, Ziqi and Yang, Shuai and Liu, Qingjie and Wang, Yunhong},
  booktitle={Proceedings of the IEEE/CVF International Conference on Computer Vision},
  pages={8384--8394},
  year={2025}
}

@inproceedings{fu2025ntire,
  title={NTIRE 2025 challenge on cross-domain few-shot object detection: Methods and results},
  author={Fu, Yuqian and Qiu, Xingyu and Ren, Bin and Fu, Yanwei and Timofte, Radu and Sebe, Nicu and Yang, Ming-Hsuan and Van Gool, Luc and Zhang, Kaijin and Nong, Qingpeng and others},
  booktitle={2025 IEEE/CVF Conference on Computer Vision and Pattern Recognition Workshops (CVPRW)},
  pages={1048--1069},
  year={2025},
  organization={IEEE}
}

@inproceedings{qiu2026second,
  title={The Second Challenge on Cross-Domain Few-Shot Object Detection at NTIRE 2026: Methods and Results},
  author={Qiu, Xingyu and Fu, Yuqian and Geng, Jiawei and Ren, Bin and Pan, Jiancheng and Wu, Zongwei and Tang, Hao and Fu, Yanwei and Timofte, Radu and Sebe, Nicu and others},
  booktitle={Proceedings of the IEEE/CVF Conference on Computer Vision and Pattern Recognition (CVPR) Workshops},
  pages={2376--2405},
  year={2026}
}

\clearpage
\appendix
\renewcommand{\topfraction}{0.9}
\renewcommand{\bottomfraction}{0.9}
\renewcommand{\textfraction}{0.05}
\renewcommand{\floatpagefraction}{0.8}
\setcounter{topnumber}{4}
\setcounter{bottomnumber}{4}
\setcounter{totalnumber}{8}
\setcounter{secnumdepth}{3}
\makeatletter
\setlength{\@fptop}{0pt}
\setlength{\@fpsep}{12pt}
\setlength{\@fpbot}{0pt plus 1fil}
\def\section{\@startsection {section}{1}{\z@}{-2.0ex plus -0.5ex minus -.2ex}{3pt plus 2pt minus 1pt}{\Large\bf\raggedright}}
\def\subsubsection{\@startsection{subsubsection}{3}{\z@}{-1.8ex plus -0.5ex minus -.2ex}{2pt plus 1pt minus 1pt}{\normalsize\bf\raggedright}}
\makeatother
\setcounter{section}{0}
\setcounter{table}{0}
\setcounter{figure}{0}
\onecolumn
\renewcommand{\thetable}{A\arabic{table}}
\renewcommand{\thefigure}{A\arabic{figure}}
\renewcommand{\thesection}{\Alph{section}}

\begin{center}
{\Large \textbf{Appendix}}
\end{center}
\vspace{1em}
\FloatBarrier

Section~\ref{sec:app_dataset} covers more dataset details; \yrq{Section~\ref{sec:model_details} gives more model details;} Section~\ref{sec:hparams} reports more training hyperparameters; Section~\ref{sec:quant} presents more quantitative results; Section~\ref{sec:qualitative} presents more qualitative results and failure-case analysis; and Section~\ref{sec:ablation} reports more ablation studies.

\section{More Dataset Details}
\label{sec:app_dataset}

\noindent
\textbf{Category Unification.}
Category names from different source datasets are normalized before constructing reference--target pairs. Figure~\ref{fig:category_unification} provides the complete category inventory: 4 categories required renaming to a unified name, and the remaining 23 already matched across source datasets and required no renaming.

\begin{figure}[htbp]
\centering
\fbox{
\begin{minipage}{0.82\linewidth}
\vspace{2pt}
\small
\textit{Categories requiring name normalization:}\\[3pt]
\setlength{\tabcolsep}{4pt}
\renewcommand{\arraystretch}{1.05}
\begin{center}
\begin{tabular}{@{}p{0.66\linewidth}l@{}}
\toprule
\textbf{Original Names} & \textbf{Unified Name} \\
\midrule
plane, aircraft & airplane \\
storage-tank, tank & storage tank \\
small vehicle, large vehicle, car, small-vehicle, large-vehicle & vehicle \\
baseball diamond & baseball field \\
\bottomrule
\end{tabular}
\end{center}

\vspace{6pt}
\small
\textit{Categories already unified (no renaming needed):} basketball court, ground track field, tennis court, bridge, ship, harbor, container, windmill, swimming pool, helicopter, golf field, expressway toll station, train station, chimney, dam, stadium, airport, expressway service area, overpass, soccer ball field, roundabout, container crane, helipad.
\vspace{2pt}
\end{minipage}
}
\caption{Complete category inventory after name normalization: 4 categories required renaming to a unified name (top), and 23 categories already matched across source datasets and required no renaming (bottom).}
\label{fig:category_unification}
\end{figure}

\noindent
\textbf{Visual Prompt Construction.}
The bounding-box prompt is the source dataset's original ground-truth box annotation for the prompted object. The mask prompt is derived from instance-segmentation masks where natively available, or by rasterizing the oriented-box annotation into an approximate mask otherwise. The point prompt is then taken as the center of the mask's largest inscribed circle, which is guaranteed to lie inside the mask. We derive it from the mask rather than the box center because the box center of an oriented or irregularly shaped object can fall away from the object itself. Bounding box is thus always available, whereas point and mask prompts exist only when a mask could be constructed; at training time, the prompt type used for a given sample is drawn uniformly at random from the types available for that reference.

\begin{figure}[htbp]
    \centering
    \includegraphics[width=1\linewidth]{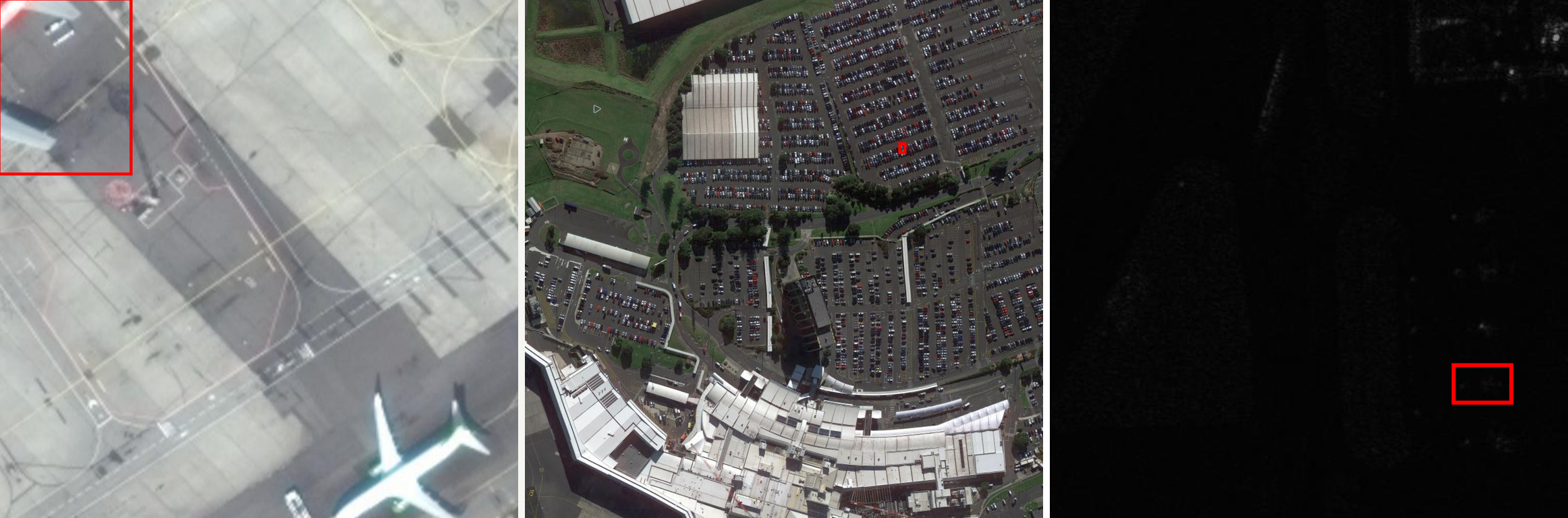}
    \caption{Examples of filtered low-quality reference images.}
    \label{fig:bad_reference}
\end{figure}

\noindent
\textbf{Quality Control.}
During benchmark construction, low-quality visual references are manually removed. Figure~\ref{fig:bad_reference} shows representative filtered cases, including truncated objects, objects that are too small to identify reliably, and SAR references with weak backscatter.

\begin{figure}[htbp]
    \centering
    \includegraphics[width=1\linewidth]{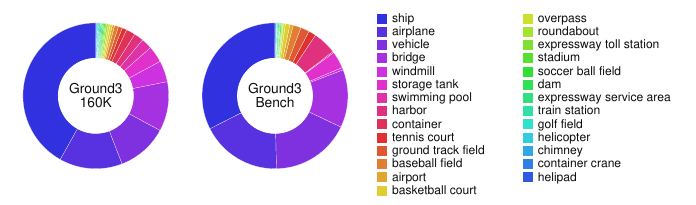}
    \caption{Category distributions of Ground3-160K and Ground3-Bench.}
    \label{fig:category_wheel}
\end{figure}

\noindent
\textbf{Category Distribution.}
Figure~\ref{fig:category_wheel} summarizes the category distributions of Ground3-160K and Ground3-Bench.

\noindent
\begin{tabular}{@{}p{0.54\linewidth}@{\hspace{0.02\linewidth}}p{0.42\linewidth}@{}}
\setlength{\parindent}{1em}
\textbf{Ground3-Bench Sample Distribution.}
Table~\ref{tab:bench_distribution} summarizes Ground3-Bench, which contains 6,000 samples evenly distributed across six reference--target settings.

\textbf{Dataset Separation.}
Ground3-Bench draws exclusively from the \emph{test} splits of DIOR and SARDet-100K and the \emph{validation} split of DOTA (v2), whereas Ground3-160K uses the \emph{trainval} splits of DIOR and SARDet-100K and the \emph{train} splits of NWPU-VHR-10, LEVIR, DOTA (v2), and SODA-A, ensuring that no benchmark image is used as either a reference or a target during training.

\textbf{Dataset Format.}
As illustrated in Figure~\ref{fig:ground3_sample}, each sample in Ground3-160K is stored as a JSON object containing the target image path, visual reference information, target annotations, and the autoregressive grounding response used for training.

The \texttt{visual\_prompt} field specifies the raw reference image and the associated bounding-box, point, or mask prompts. The \texttt{prompt\_class} field provides the corresponding category names, and the \texttt{label} field contains the target-image boxes for those categories. The \texttt{response} field encodes the training target as category names followed by discretized location tokens.

Ground3-Bench follows the same core format but omits the \texttt{response} field because it is used only for inference-time evaluation. It additionally includes \texttt{modal\_type} and \texttt{pair\_type}, which support grouping by modality configuration and dataset pair.
&
\centering
\small
\setlength{\tabcolsep}{4pt}
\renewcommand{\arraystretch}{1.1}
\begin{tabular}[t]{l l r}
\toprule
\textbf{Setting} & \textbf{Dataset Pair} & \textbf{Samples} \\
\midrule
\multirow{4}{*}{OPT\refto{}OPT} & DIOR\refto{}DIOR & 250 \\
 & DOTA\refto{}DOTA & 250 \\
 & DIOR\refto{}DOTA & 250 \\
 & DOTA\refto{}DIOR & 250 \\
\midrule
\multirow{2}{*}{OPT\refto{}SAR} & DIOR\refto{}SARDet & 500 \\
 & DOTA\refto{}SARDet & 500 \\
\midrule
\multirow{2}{*}{SAR\refto{}OPT} & SARDet\refto{}DIOR & 500 \\
 & SARDet\refto{}DOTA & 500 \\
\midrule
SAR\refto{}SAR & SARDet\refto{}SARDet & 1000 \\
\midrule
\multirow{2}{*}{TEXT\refto{}OPT} & TEXT\refto{}DIOR & 500 \\
 & TEXT\refto{}DOTA & 500 \\
\midrule
TEXT\refto{}SAR & TEXT\refto{}SARDet & 1000 \\
\bottomrule
\end{tabular}
\captionof{table}{Ground3-Bench dataset-pair distribution.}
\label{tab:bench_distribution}
\mbox{}\\
\end{tabular}

\clearpage
\begin{figure*}[htbp]
\centering
\begin{minipage}{0.95\textwidth}
\begin{lstlisting}[
basicstyle=\ttfamily\small,
breaklines=true,
breakatwhitespace=false,
columns=fullflexible,
frame=single,
postbreak=\mbox{\textcolor{gray}{$\hookrightarrow$}\space}
]
{
  "file_name": "/path/NWPU-VHR-10/positive image set/236.jpg",
  "id": 18,
  "width": 832,
  "height": 596,
  "visual_prompt": {
    "image_path": "/path/NWPU-VHR-10/positive image set/641.jpg",
    "width": 928,
    "height": 540,
    "bbox_prompt": [
      [550.0, 31.0, 615.0, 89.0],
      [222.0, 72.0, 557.0, 357.0]
    ],
    "point_prompt": [
      [581, 66],
      [431, 237]
    ],
    "mask_prompt": [
      {
        "size": [540, 928],
        "counts": "VSR97d`03M2O2M3N2M2N3N1N101N1O101N100O2N100O2N100O1M3K5L4O2N1O1O100000..."
      },
      {
        "size": [540, 928],
        "counts": "bhe32j`01O1N2O1N2O1N2O1O1N2O1N2O1O1N2M3L4K4M4K5L4L4M3M3L4M3M3M3M3M3M3L..."
      }
    ],
    "prompt_class": [
      "baseball field",
      "ground track field"
    ]
  },
  "label": [
    [
      [398.0, 218.0, 505.0, 306.0],
      [227.0, 452.0, 323.0, 545.0]
    ],
    [
      [268.0, 32.0, 593.0, 203.0]
    ]
  ],
  "response": "baseball field<loc_478><loc_365><loc_606><loc_513><loc_272><loc_758><loc_388><loc_914>ground track field<loc_322><loc_53><loc_712><loc_340>"
}
\end{lstlisting}
\end{minipage}
\caption{An example sample from the \textbf{Ground3-160K} dataset.}
\label{fig:ground3_sample}
\end{figure*}

\section{More Model Details}
\label{sec:model_details}

\noindent
\yrq{\textbf{Text Encoding.}
We use a fixed task template $T_{\text{template}}$: ``Locate all instances of the target category in the image using the provided reference: \{input\}''. The placeholder is filled with $T_{\text{text}}=$``The prompted category is $c$.'' for text references, $T_{\text{visual}}=$``The target category is highlighted by a red visual prompt in the second image.'' for visual references, or their concatenation for joint references. The resulting tokens are appended to the visual tokens $\mathbf{X}_{\mathrm{vis}}$ (target tokens, followed by reference tokens for visual and joint references) before language-model processing.}

\noindent
\yrq{\textbf{Coordinate Representation.}
Continuous coordinates are normalized to $[0,1]$ and quantized into 1000 equally-spaced levels, each mapped to a unique special token (\texttt{<loc\_0>}--\texttt{<loc\_999>}). A bounding box is thus represented by exactly four tokens, fixing per-box decoding cost and reducing sequence length compared with raw coordinate strings.}

\section{More Training Hyperparameters}
\label{sec:hparams}
\yrq{The base model, initialized from Florence-2-large, comprises a 360.6M vision encoder, a 2.1M projection, and a 413.6M LLM backbone (0.78B total), enlarged to 0.85B once Stage~2 expands selected vision-encoder FFNs into OPT/SAR ModalityFFN expert pairs.} The three training stages share the optimizer family and effective batch size but differ in data, learning rate, and trainable modules. Table~\ref{tab:stage_hparams} lists the complete configuration of each stage. Stages~1 and 2 update the full model at a learning rate of $2\times10^{-5}$, whereas Stage~3 freezes the vision encoder and optimizes the projection layer and LLM at $5\times10^{-7}$. All three stages use AdamW, an effective batch size of 32, a cosine schedule with a 0.03 warm-up ratio, and the same 2:2:1 mixture of visual, text, and combined references. In Stage~2 (contrastive alignment), each ModalityFFN expert pair is initialized by retaining the warmup-stage FFN as the OPT expert and copying it once to initialize the SAR expert; the two experts then specialize gradually during training. This stage interleaves one alignment micro-batch with every seven grounding micro-batches and uses InfoNCE with $\tau{=}0.1$. Stage~3 uses four rollouts per prompt, temperature 1.0, top-$p$ 0.95, a clipping range of 0.2, and a KL weight of 0.04.

\begin{table*}[htbp]
\centering
\small
\setlength{\tabcolsep}{3pt}
\renewcommand{\arraystretch}{1.2}
\begin{tabular}{l c c c}
\toprule
& \textbf{Stage 1: Grounding Warmup} & \textbf{Stage 2: Contrastive Alignment} & \textbf{Stage 3: MA-GRPO} \\
\midrule
Initialization & Florence-2-large & Stage-1 weights & Stage-2 weights \\
Training data & Ground3-160K & Ground3-160K + 64K OPT--SAR pairs & 20\% of Ground3-160K \\
Epochs & 5 & 1 & 1 \\
Effective batch size & 32 & 32 & 32 \\
Optimizer & AdamW & AdamW & AdamW \\
Learning rate & $2\times10^{-5}$ & $2\times10^{-5}$ & $5\times10^{-7}$ \\
LR schedule & cosine, warm-up ratio 0.03 & cosine, warm-up ratio 0.03 & cosine, warm-up ratio 0.03 \\
Trainable modules & full model (0.78B) & full model (0.85B) & projection + LLM (vision frozen) \\
ModalityFFN placement & -- & $[[0],[0],[0,2,4,6,8],[0]]$ & $[[0],[0],[0,2,4,6,8],[0]]$ \\
Reference modes (V:T:V+T) & 2:2:1 & 2:2:1 & 2:2:1 \\
Visual prompt type & random (box/point/mask) & random (box/point/mask) & random (box/point/mask) \\
Alignment micro-batches & -- & 1 of every 8 (7:1 interleave) & -- \\
InfoNCE configuration & -- & $\tau{=}0.1$, $\lambda_{1,2,3}{=}1/3$, loss weight 0.5 & -- \\
Rollouts / sampling & -- & -- & $G{=}4$, temperature 1.0, top-$p$ 0.95 \\
Clip range / KL weight & -- & -- & $\epsilon{=}0.2$, $\beta{=}0.04$ \\
\bottomrule
\end{tabular}
\caption{Per-stage training hyperparameters of the Ground3 three-stage pipeline.}
\label{tab:stage_hparams}
\end{table*}

\FloatBarrier

\section{More Quantitative Results}
\label{sec:quant}

\noindent
\textbf{Additional Zero-Shot MLLMs.}
Table~\ref{tab:zeroshot_extra} reports three additional zero-shot models: Qwen2.5-VL-3B, Qwen2.5-VL-7B, and InternVL3.5-38B. Their performance remains low under both visual-reference and text-reference settings, consistent with the zero-shot results reported in the main paper.

\begin{table*}[htbp]
\centering
\small
\setlength{\tabcolsep}{1.5pt}
\renewcommand{\arraystretch}{1.15}
\begin{tabular}{l c c c c c c c c c c c}
\toprule
& & \multicolumn{7}{c}{\textbf{Visual Reference}} & \multicolumn{3}{c}{\textbf{Text Reference}} \\
\cmidrule(lr){3-9}\cmidrule(lr){10-12}
\textbf{Model} & \textbf{Params}
& \multicolumn{3}{c}{\textbf{OPT\refto{}OPT}} & \textbf{OPT\refto{}SAR} & \textbf{SAR\refto{}OPT} & \textbf{SAR\refto{}SAR} & \multirow{2}{*}{\textbf{Overall}}
& \textbf{TEXT\refto{}OPT} & \textbf{TEXT\refto{}SAR} & \multirow{2}{*}{\textbf{Overall}} \\
\cmidrule(lr){3-5}\cmidrule(lr){6-6}\cmidrule(lr){7-7}\cmidrule(lr){8-8}\cmidrule(lr){10-10}\cmidrule(lr){11-11}
& & \shortstack{\textit{Within-}\\\textit{dataset}} & \shortstack{\textit{Cross-}\\\textit{dataset}} & \textit{Overall} & \shortstack{\textit{Cross-}\\\textit{modal}} & \shortstack{\textit{Cross-}\\\textit{modal}} & \textit{Mixed} & & \shortstack{\textit{Cross-}\\\textit{modal}} & \shortstack{\textit{Cross-}\\\textit{modal}} & \\
\midrule
Qwen2.5-VL-3B & 3B & 9.8 & 6.1 & \cellcolor{overallcolor}9.6 & 0.2 & 2.5 & 4.1 & \cellcolor{overallcolor}9.8 & 6.6 & 6.8 & \cellcolor{overallcolor}7.2 \\
Qwen2.5-VL-7B & 7B & 15.4 & 8.2 & \cellcolor{overallcolor}15.6 & 0.3 & 1.9 & 4.5 & \cellcolor{overallcolor}15.6 & 7.0 & 6.4 & \cellcolor{overallcolor}7.3 \\
InternVL3.5-38B & 38B & 7.4 & 2.7 & \cellcolor{overallcolor}7.2 & 0.0 & 7.3 & 1.1 & \cellcolor{overallcolor}7.8 & 8.7 & 0.5 & \cellcolor{overallcolor}6.0 \\
\bottomrule
\end{tabular}
\caption{Additional zero-shot MLLMs on Ground3-Bench (IoU=0.25).}
\label{tab:zeroshot_extra}
\end{table*}

\noindent
\textbf{Held-Out-Category Few-Shot Adaptation.}
Table~\ref{tab:fewshot_full_sup} reports few-shot adaptation on three categories excluded from all three training stages (airplane, baseball field, and tennis court). For each category, we fine-tune the base model on 5 randomly drawn Ground3-160K samples for 50 epochs and evaluate on that category alone; the full-data row is the final model trained on the complete Ground3-160K. With only five examples, the model reaches 72.6, 74.0, and 74.8 F1 on OPT\refto{}OPT for airplane, baseball field, and tennis court, respectively, demonstrating effective adaptation to held-out categories under extremely limited supervision. The lower airplane aggregate indicates that cross-modal adaptation remains more challenging in this five-shot regime.

\begin{table}[htbp]
\centering
\small
\setlength{\tabcolsep}{4pt}
\renewcommand{\arraystretch}{1.1}
\begin{tabular}{l l c c c c c c c}
\toprule
\multirow{2}{*}{\textbf{Category}} & \multirow{2}{*}{\textbf{Setting}}
& \multicolumn{3}{c}{\textbf{OPT\refto{}OPT}}
& \textbf{OPT\refto{}SAR}
& \textbf{SAR\refto{}OPT}
& \textbf{SAR\refto{}SAR}
& \multirow{2}{*}{\textbf{Overall}} \\
\cmidrule(lr){3-5}
\cmidrule(lr){6-6}
\cmidrule(lr){7-7}
\cmidrule(lr){8-8}
& & \textit{Within-dataset} & \textit{Cross-dataset} & \textit{Overall} & \textit{Cross-modal} & \textit{Cross-modal} & \textit{Mixed} & \\
\midrule
\multirow{2}{*}{Airplane}
& 5-shot  & 65.7 & 79.6 & \cellcolor{overallcolor}72.6 & 16.9 & 67.9 & 15.4 & \cellcolor{overallcolor}45.9 \\
& Full   & \textbf{89.0} & \textbf{92.7} & \cellcolor{overallcolor}\textbf{90.8} & \textbf{82.8} & \textbf{89.8} & \textbf{86.4} & \cellcolor{overallcolor}\textbf{87.6} \\
\midrule
\multirow{2}{*}{Baseball Field}
& 5-shot  & 76.5 & 71.4 & \cellcolor{overallcolor}74.0 & - & - & - & \cellcolor{overallcolor}74.0 \\
& Full   & \textbf{87.7} & \textbf{90.4} & \cellcolor{overallcolor}\textbf{89.0} & - & - & - & \cellcolor{overallcolor}\textbf{89.0} \\
\midrule
\multirow{2}{*}{Tennis Court}
& 5-shot  & 67.1 & 79.8 & \cellcolor{overallcolor}74.8 & - & - & - & \cellcolor{overallcolor}74.8 \\
& Full   & \textbf{93.6} & \textbf{91.6} & \cellcolor{overallcolor}\textbf{92.3} & - & - & - & \cellcolor{overallcolor}\textbf{92.3} \\
\bottomrule
\end{tabular}
\caption{
Few-shot and fully supervised comparison (F1-score \%) on Ground3-Bench under 5-shot and full Ground3-160K settings.
``-'' indicates that the category is absent under that distribution in Ground3-Bench.
}
\label{tab:fewshot_full_sup}
\end{table}

\noindent
\textbf{Additional Evaluation Protocols.}
Beyond the experiments in the main paper, we additionally report Ground3 and representative RS-specialized baselines at IoU thresholds of 0.25, 0.50, and 0.75 in Table~\ref{tab:multi_iou_eval}. Under the visual-reference setting, Ground3 achieves overall F1 scores of 80.2, 76.9, and 60.9 at these thresholds, respectively; under the text-reference setting, it obtains 79.9, 75.6, and 54.1. These results remain above both RS-specialized baselines at every reported threshold. Notably, the main paper uses F1 as the primary metric because generative MLLMs produce coordinates as text tokens rather than confidence-calibrated boxes; to obtain an mAP-style result, we assign each generated box a default confidence score of 1.0, yielding Table~\ref{tab:map_eval}. Under this protocol, Ground3 obtains 59.3 mAP50 with visual references and 60.9 with text references, compared with 21.9 and 6.7 for VHM and 15.6 and 7.7 for EarthDial.

\begin{table*}[htbp]
\centering
\small
\setlength{\tabcolsep}{0.7pt}
\renewcommand{\arraystretch}{1.15}
\begin{tabular}{l@{\hspace{5pt}}l c c c c c c c c c c c}
\toprule
& & & \multicolumn{7}{c}{\textbf{Visual Reference}} & \multicolumn{3}{c}{\textbf{Text Reference}} \\
\cmidrule(lr){4-10}\cmidrule(lr){11-13}
\textbf{IoU} & \textbf{Model} & \textbf{Params}
& \multicolumn{3}{c}{\textbf{OPT\refto{}OPT}} & \textbf{OPT\refto{}SAR} & \textbf{SAR\refto{}OPT} & \textbf{SAR\refto{}SAR} & \multirow{2}{*}{\textbf{Overall}}
& \textbf{TEXT\refto{}OPT} & \textbf{TEXT\refto{}SAR} & \multirow{2}{*}{\textbf{Overall}}\\
\cmidrule(lr){4-6}\cmidrule(lr){7-7}\cmidrule(lr){8-8}\cmidrule(lr){9-9}\cmidrule(lr){11-11}\cmidrule(lr){12-12}
& & & \shortstack{\textit{Within-}\\\textit{dataset}} & \shortstack{\textit{Cross-}\\\textit{dataset}} & \textit{Overall} & \shortstack{\textit{Cross-}\\\textit{modal}} & \shortstack{\textit{Cross-}\\\textit{modal}} & \textit{Mixed} & & \shortstack{\textit{Cross-}\\\textit{modal}} & \shortstack{\textit{Cross-}\\\textit{modal}} & \\
\midrule
\multirow{3}{*}{0.25} & VHM (FT) & 7B & 43.4 & 18.1 & \cellcolor{overallcolor}40.1 & 43.8 & 5.4 & 48.5 & \cellcolor{overallcolor}40.1 & 11.7 & 41.5 & \cellcolor{overallcolor}15.6\\
& EarthDial (FT) & 4B & 45.8 & 30.0 & \cellcolor{overallcolor}44.9 & 44.6 & 17.0 & 41.7 & \cellcolor{overallcolor}45.9 & 18.2 & 42.5 & \cellcolor{overallcolor}23.0\\
& \textbf{Ground3 (Ours)} & 0.85B & \textbf{79.4} & \textbf{59.3} & \cellcolor{overallcolor}\textbf{78.9} & \textbf{88.3} & \textbf{79.3} & \textbf{86.0} & \cellcolor{overallcolor}\textbf{80.2} & \textbf{78.8} & \textbf{86.3} & \cellcolor{overallcolor}\textbf{79.9}\\
\midrule
\multirow{3}{*}{0.50} & VHM (FT) & 7B & 32.9 & 11.2 & \cellcolor{overallcolor}30.2 & 29.2 & 2.6 & 35.5 & \cellcolor{overallcolor}30.4 & 5.4 & 27.5 & \cellcolor{overallcolor}8.6\\
& EarthDial (FT) & 4B & 32.4 & 19.2 & \cellcolor{overallcolor}32.0 & 22.0 & 7.7 & 24.3 & \cellcolor{overallcolor}32.5 & 7.9 & 26.5 & \cellcolor{overallcolor}11.1\\
& \textbf{Ground3 (Ours)} & 0.85B & \textbf{76.8} & \textbf{56.6} & \cellcolor{overallcolor}\textbf{75.7} & \textbf{82.3} & \textbf{75.2} & \textbf{82.6} & \cellcolor{overallcolor}\textbf{76.9} & \textbf{74.6} & \textbf{82.5} & \cellcolor{overallcolor}\textbf{75.6}\\
\midrule
\multirow{3}{*}{0.75} & VHM (FT) & 7B & 15.6 & 5.4 & \cellcolor{overallcolor}14.0 & 9.4 & 0.9 & 14.2 & \cellcolor{overallcolor}14.1 & 1.3 & 8.6 & \cellcolor{overallcolor}2.3\\
& EarthDial (FT) & 4B & 11.2 & 7.4 & \cellcolor{overallcolor}10.9 & 5.3 & 1.7 & 6.7 & \cellcolor{overallcolor}11.0 & 1.7 & 5.8 & \cellcolor{overallcolor}2.6\\
& \textbf{Ground3 (Ours)} & 0.85B & \textbf{62.0} & \textbf{45.8} & \cellcolor{overallcolor}\textbf{60.4} & \textbf{64.8} & \textbf{55.6} & \textbf{61.7} & \cellcolor{overallcolor}\textbf{60.9} & \textbf{54.8} & \textbf{61.8} & \cellcolor{overallcolor}\textbf{54.1}\\
\bottomrule
\end{tabular}
\caption{F1-score (\%) comparison between Ground3 and representative RS-specialized MLLMs on Ground3-Bench under IoU thresholds of 0.25, 0.50, and 0.75.}
\label{tab:multi_iou_eval}
\end{table*}

\begin{table*}[htbp]
\centering
\small
\setlength{\tabcolsep}{1.5pt}
\renewcommand{\arraystretch}{1.15}
\begin{tabular}{l c c c c c c c c c c c}
\toprule
& & \multicolumn{7}{c}{\textbf{Visual Reference}} & \multicolumn{3}{c}{\textbf{Text Reference}} \\
\cmidrule(lr){3-9}\cmidrule(lr){10-12}
\textbf{Model} & \textbf{Params}
& \multicolumn{3}{c}{\textbf{OPT\refto{}OPT}} & \textbf{OPT\refto{}SAR} & \textbf{SAR\refto{}OPT} & \textbf{SAR\refto{}SAR} & \multirow{2}{*}{\textbf{Overall}}
& \textbf{TEXT\refto{}OPT} & \textbf{TEXT\refto{}SAR} & \multirow{2}{*}{\textbf{Overall}} \\
\cmidrule(lr){3-5}
& & \shortstack{\textit{Within-}\\\textit{dataset}} & \shortstack{\textit{Cross-}\\\textit{dataset}} & \textit{Overall} & \shortstack{\textit{Cross-}\\\textit{modal}} & \shortstack{\textit{Cross-}\\\textit{modal}} & \textit{Mixed} & & \shortstack{\textit{Cross-}\\\textit{modal}} & \shortstack{\textit{Cross-}\\\textit{modal}} & \\
\midrule
VHM (FT)      & 7B  & 22.2 & 10.3 & \cellcolor{overallcolor}21.6 & 18.1 & 7.8  & 23.2 & \cellcolor{overallcolor}21.9 & 5.9  & 17.4 & \cellcolor{overallcolor}6.7  \\
EarthDial (FT) & 4B  & 16.0 & 8.3  & \cellcolor{overallcolor}15.5 & 10.2 & 6.7  & 13.1 & \cellcolor{overallcolor}15.6 & 7.1  & 15.8 & \cellcolor{overallcolor}7.7  \\
\textbf{Ground3 (Ours)} & 0.85B & \textbf{58.0} & \textbf{57.0} & \cellcolor{overallcolor}\textbf{57.5} & \textbf{73.3} & \textbf{60.4} & \textbf{69.5} & \cellcolor{overallcolor}\textbf{59.3} & \textbf{60.0} & \textbf{70.0} & \cellcolor{overallcolor}\textbf{60.9} \\
\bottomrule
\end{tabular}
\caption{mAP50 (\%) comparison between Ground3 and representative RS-specialized MLLMs on Ground3-Bench. Each generated box is assigned a confidence score of 1.0.}
\label{tab:map_eval}
\end{table*}

\FloatBarrier
\section{More Qualitative Results and Failure Analysis}
\label{sec:qualitative}

\begin{figure*}[htbp]
    \centering
    \includegraphics[width=\textwidth]{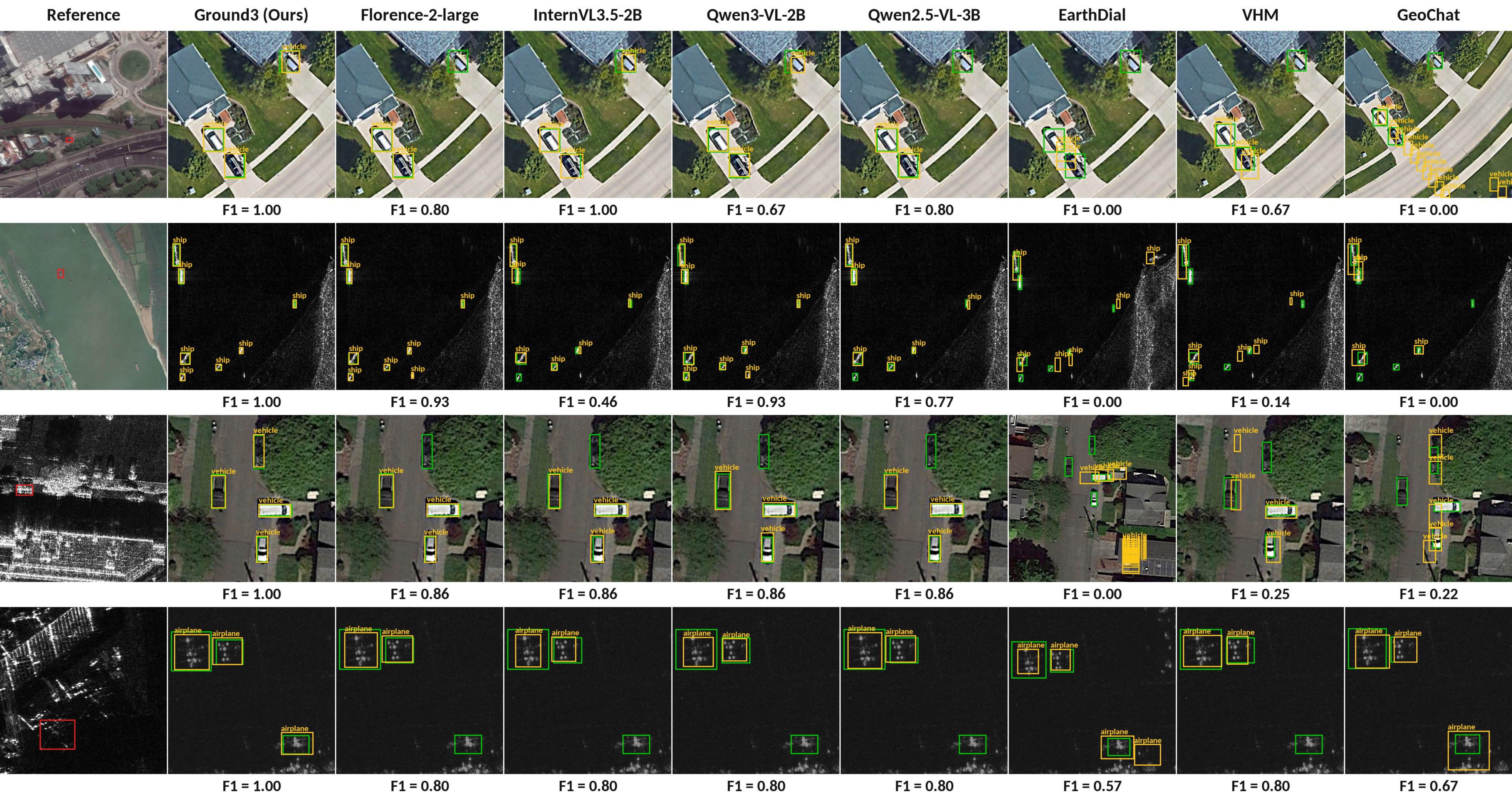}
    \caption{\textbf{Qualitative comparison with all fine-tuned baselines on Ground3-Bench.} The first column shows the reference image with the prompted instance boxed in red; the remaining columns show each model's grounding results, with ground-truth boxes in green, predicted boxes in yellow, and per-example F1 (IoU\,=\,0.5) below each panel. Rows follow OPT\refto{}OPT, OPT\refto{}SAR, SAR\refto{}OPT, and SAR\refto{}SAR (top to bottom).}
    \label{fig:supp_qualitative_all}
\end{figure*}

\noindent
\textbf{Comparison with All Fine-Tuned Baselines.}
Figure~\ref{fig:supp_qualitative_all} extends the qualitative comparison in the main paper to every fine-tuned baseline reported in Table~1. Ground3 consistently produces the tightest, most complete localizations.

\FloatBarrier
\noindent
\textbf{Additional Qualitative Examples.}
Figure~\ref{fig:qualitative_examples} presents additional Ground3 examples involving multi-class queries, diverse visual prompt types (bounding boxes, masks, and points), and dense scenes with numerous small instances. Ground3 performs well across these challenging scenarios, correctly identifying the prompted categories and localizing most target instances.

\begin{center}
    \begin{minipage}[t]{0.40\linewidth}
        \centering
        \includegraphics[width=\linewidth]{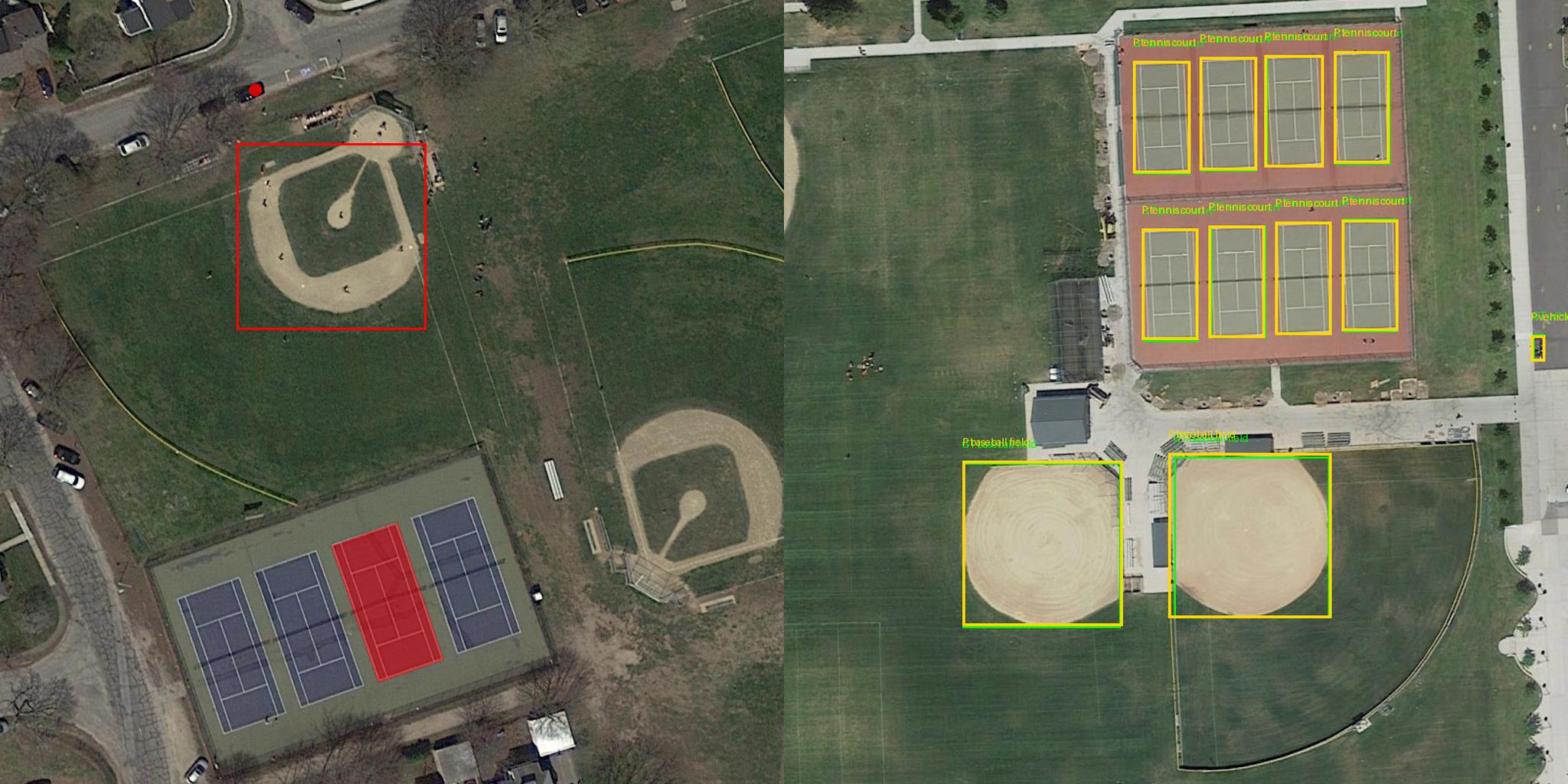}
    \end{minipage}
    \hspace{0.02\linewidth}
    \begin{minipage}[t]{0.40\linewidth}
        \centering
        \includegraphics[width=\linewidth]{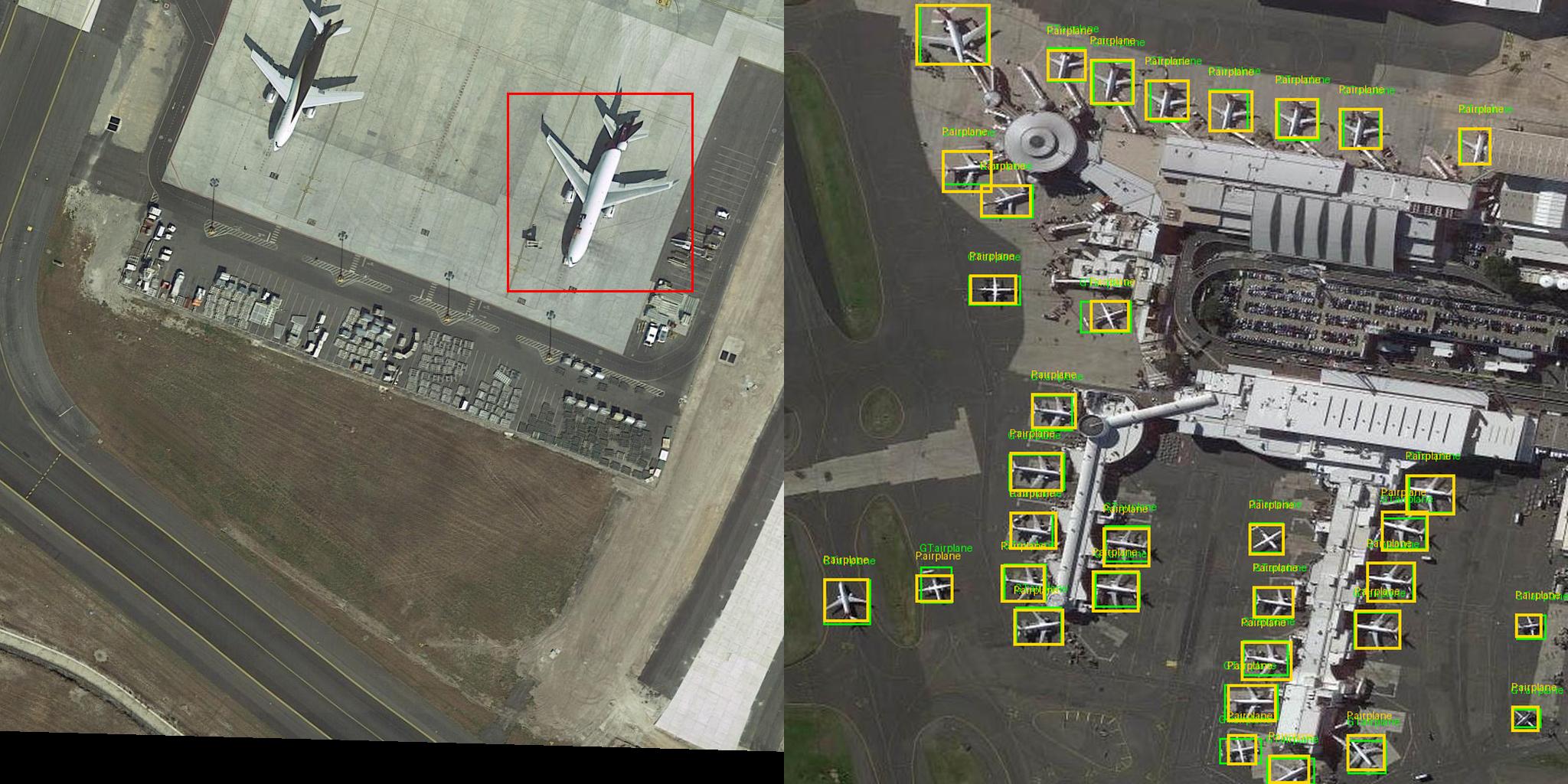}
    \end{minipage}

    \small (a) OPT\refto{}OPT examples.

    \vspace{0.5em}

    \begin{minipage}[t]{0.40\linewidth}
        \centering
        \includegraphics[width=\linewidth]{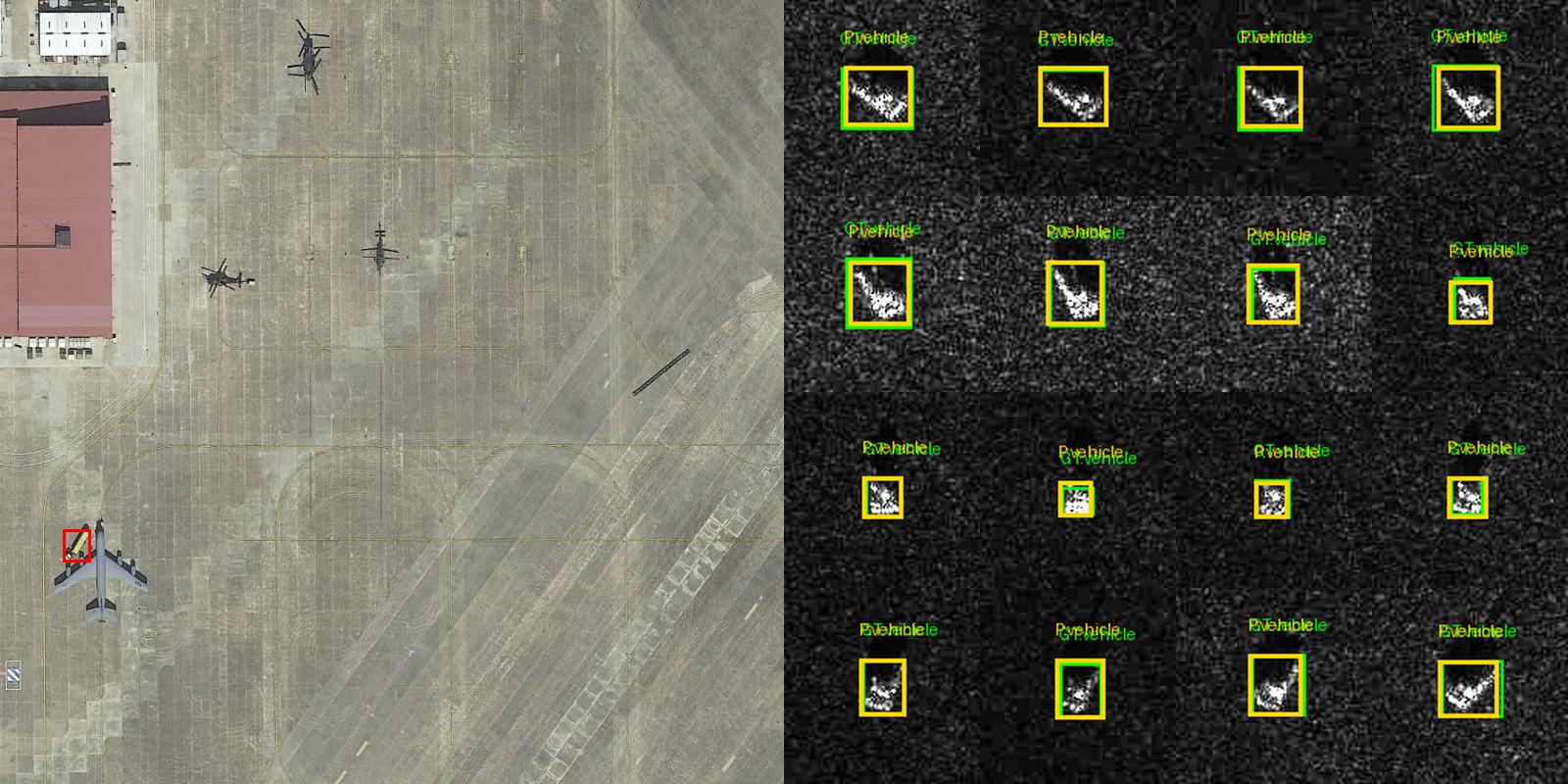}
    \end{minipage}
    \hspace{0.02\linewidth}
    \begin{minipage}[t]{0.40\linewidth}
        \centering
        \includegraphics[width=\linewidth]{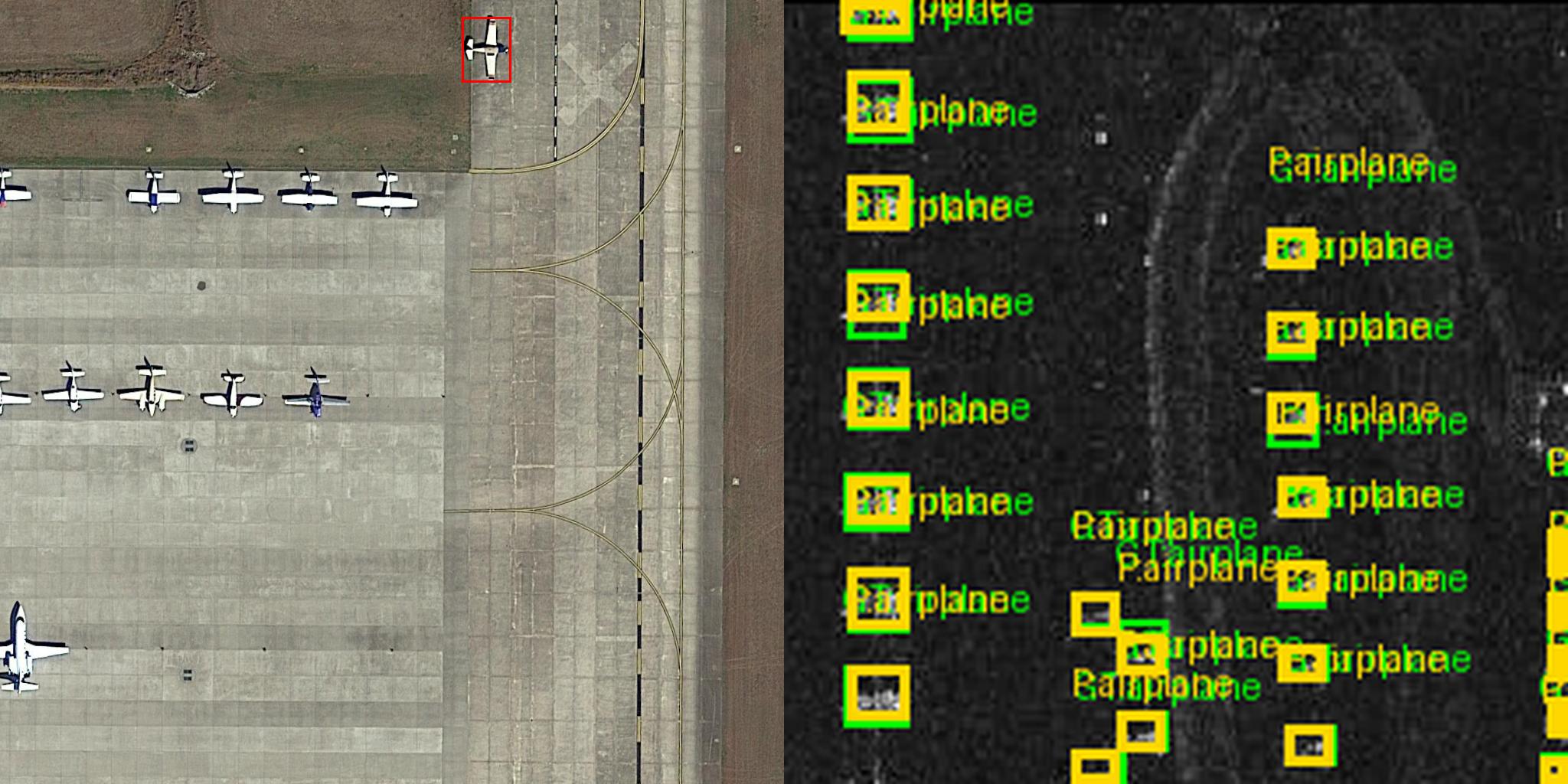}
    \end{minipage}

    \small (b) OPT\refto{}SAR examples.

    \vspace{0.5em}

    \begin{minipage}[t]{0.40\linewidth}
        \centering
        \includegraphics[width=\linewidth]{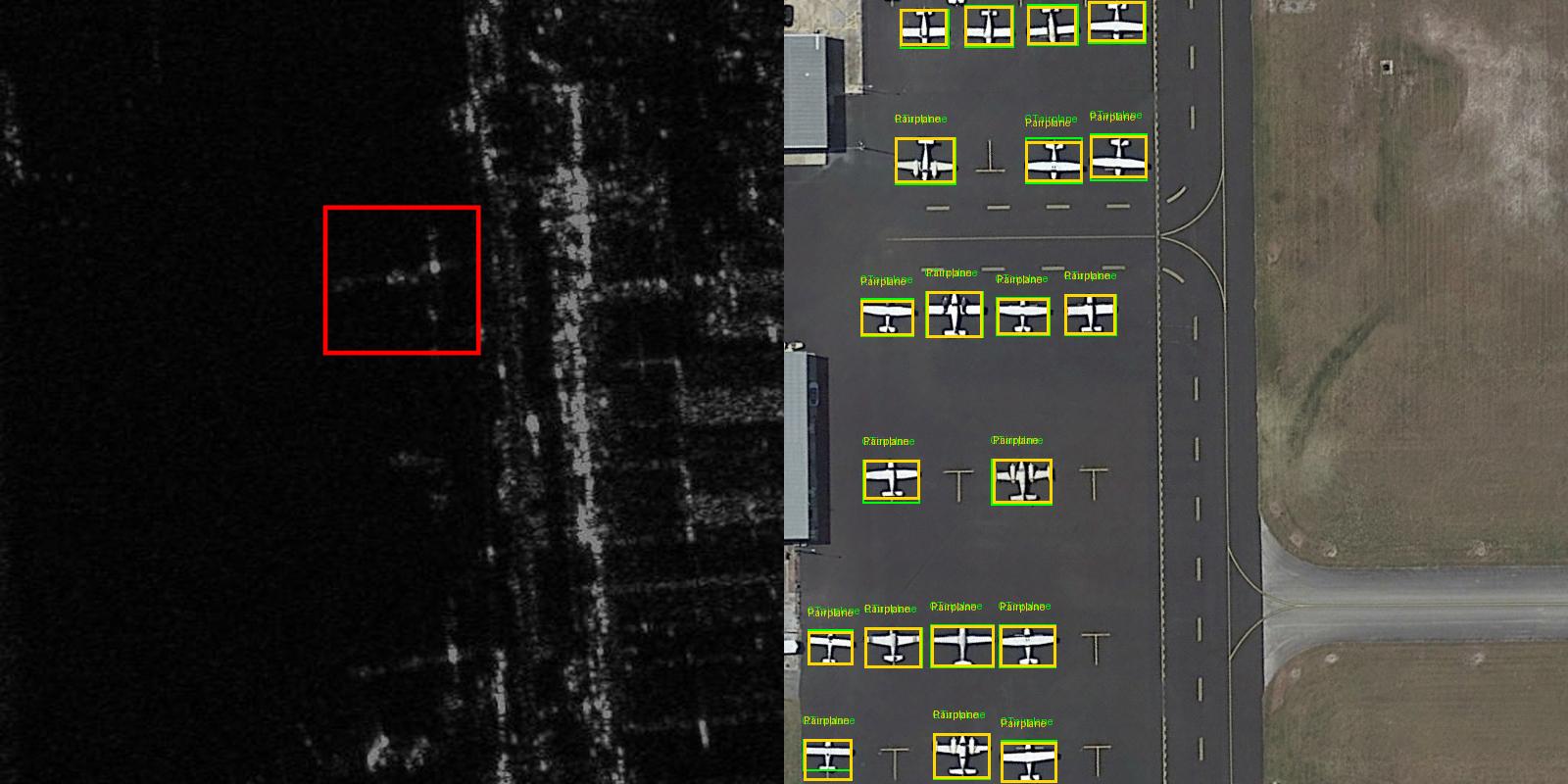}
    \end{minipage}
    \hspace{0.02\linewidth}
    \begin{minipage}[t]{0.40\linewidth}
        \centering
        \includegraphics[width=\linewidth]{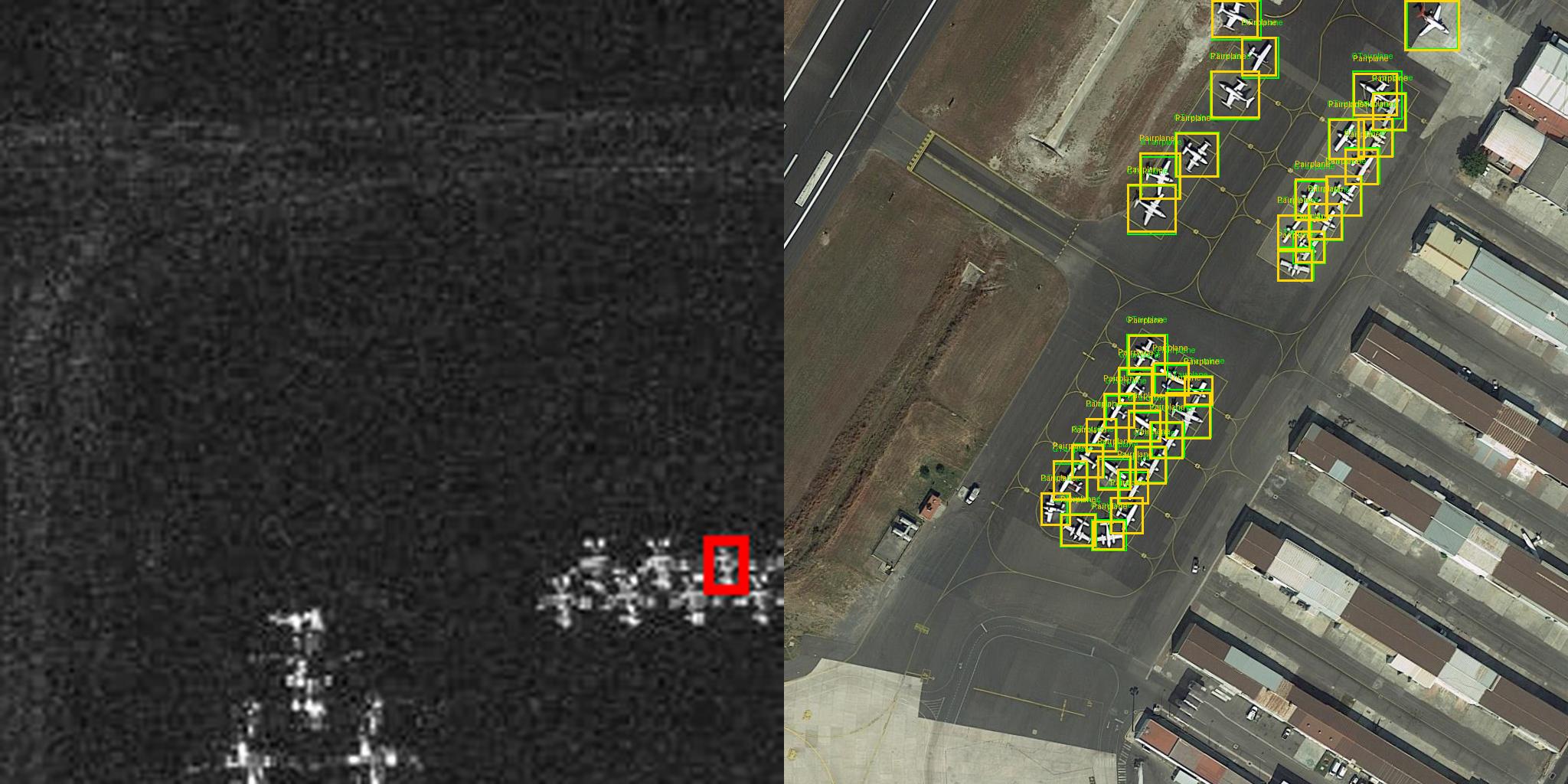}
    \end{minipage}

    \small (c) SAR\refto{}OPT examples.

    \vspace{0.5em}

    \begin{minipage}[t]{0.40\linewidth}
        \centering
        \includegraphics[width=\linewidth]{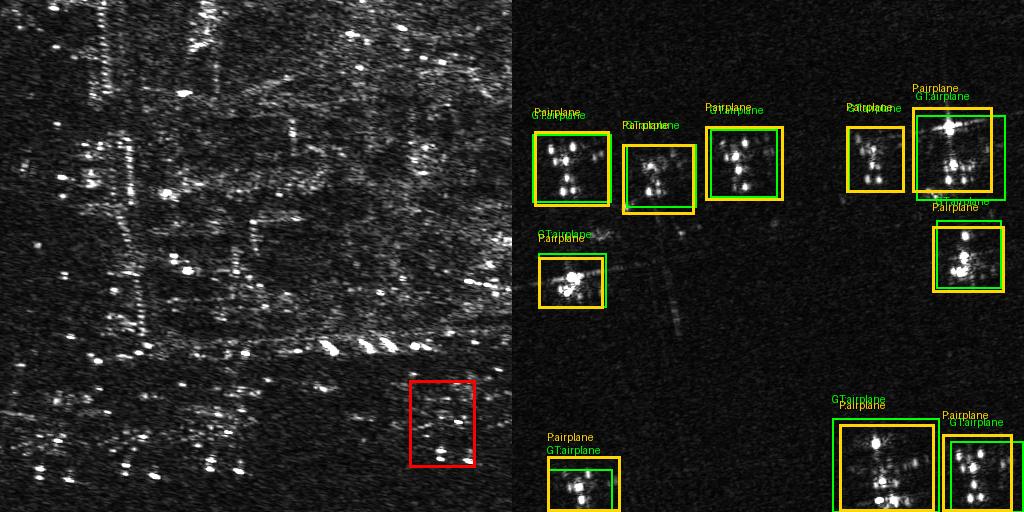}
    \end{minipage}
    \hspace{0.02\linewidth}
    \begin{minipage}[t]{0.40\linewidth}
        \centering
        \includegraphics[width=\linewidth]{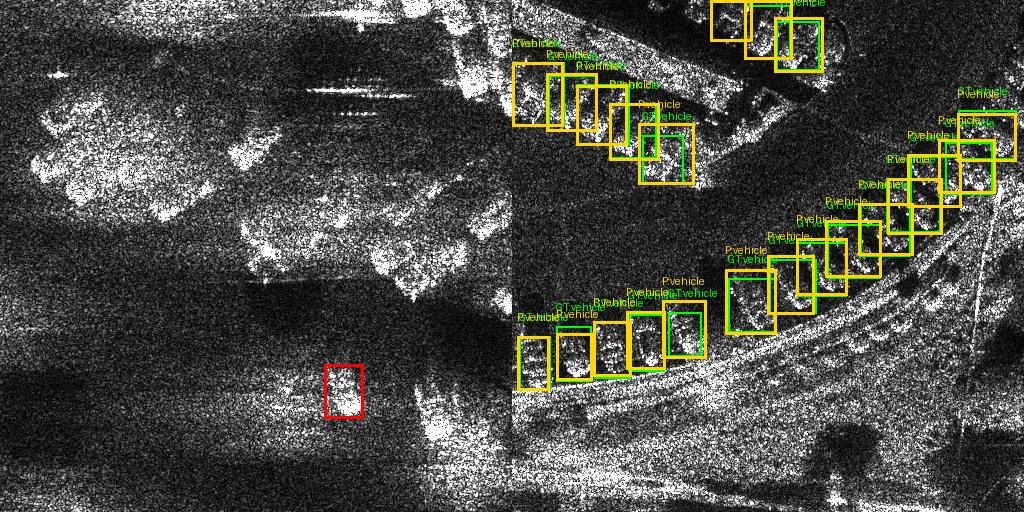}
    \end{minipage}

    \small (d) SAR\refto{}SAR examples.

    \captionof{figure}{Qualitative examples of Ground3. Red visual prompts (boxes, masks or points) indicate the reference instances; green and yellow boxes denote ground truth and predictions, respectively. Predicted boxes are labeled with the predicted category (P:).}
    \label{fig:qualitative_examples}
\end{center}

\begin{figure}[htbp]
    \centering

    \begin{minipage}[t]{0.40\linewidth}
        \centering
        \includegraphics[width=\linewidth]{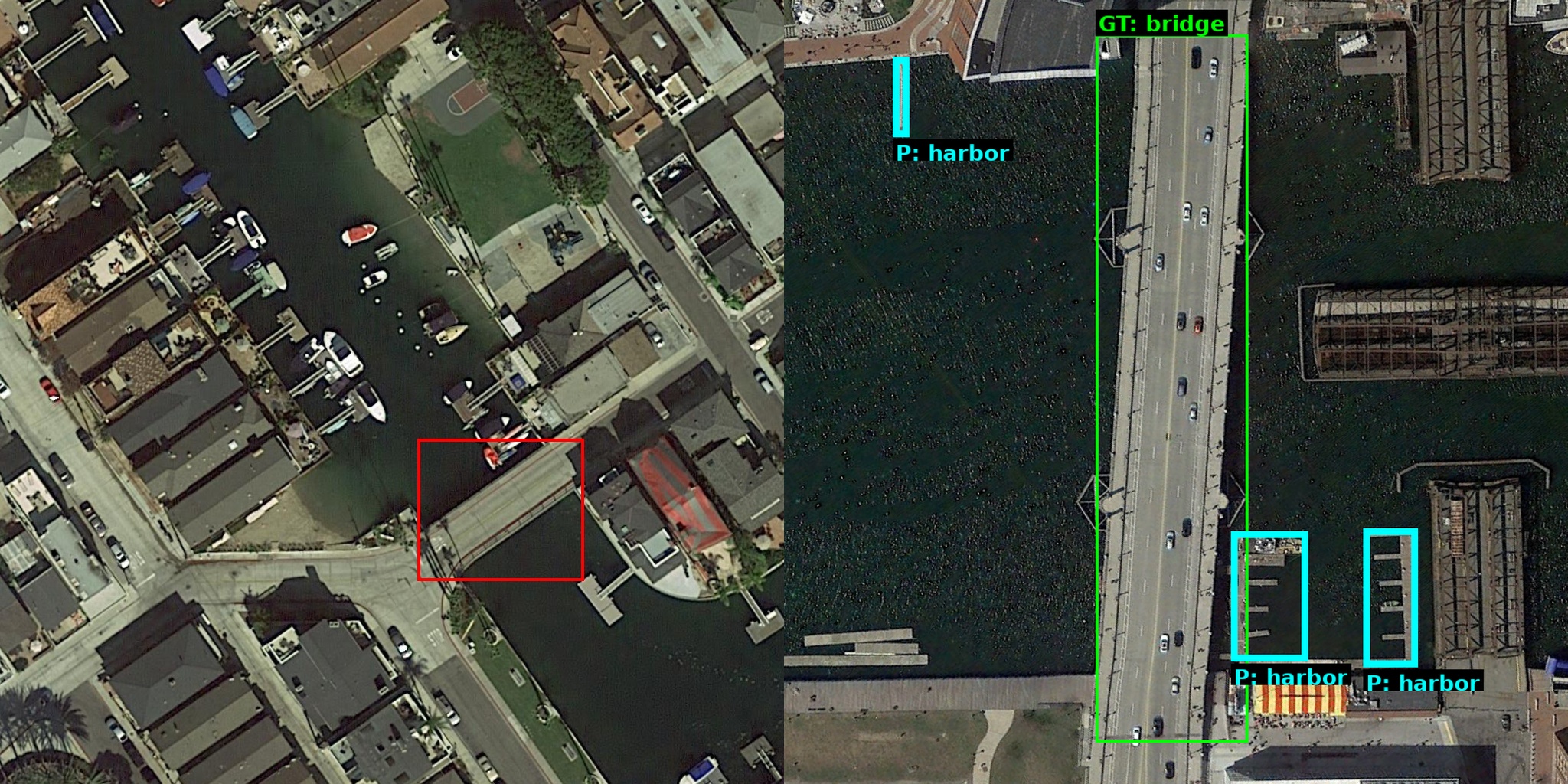}
        \small (a) A bridge reference is misinterpreted as a harbor.
    \end{minipage}
    \hspace{0.02\linewidth}
    \begin{minipage}[t]{0.40\linewidth}
        \centering
        \includegraphics[width=\linewidth]{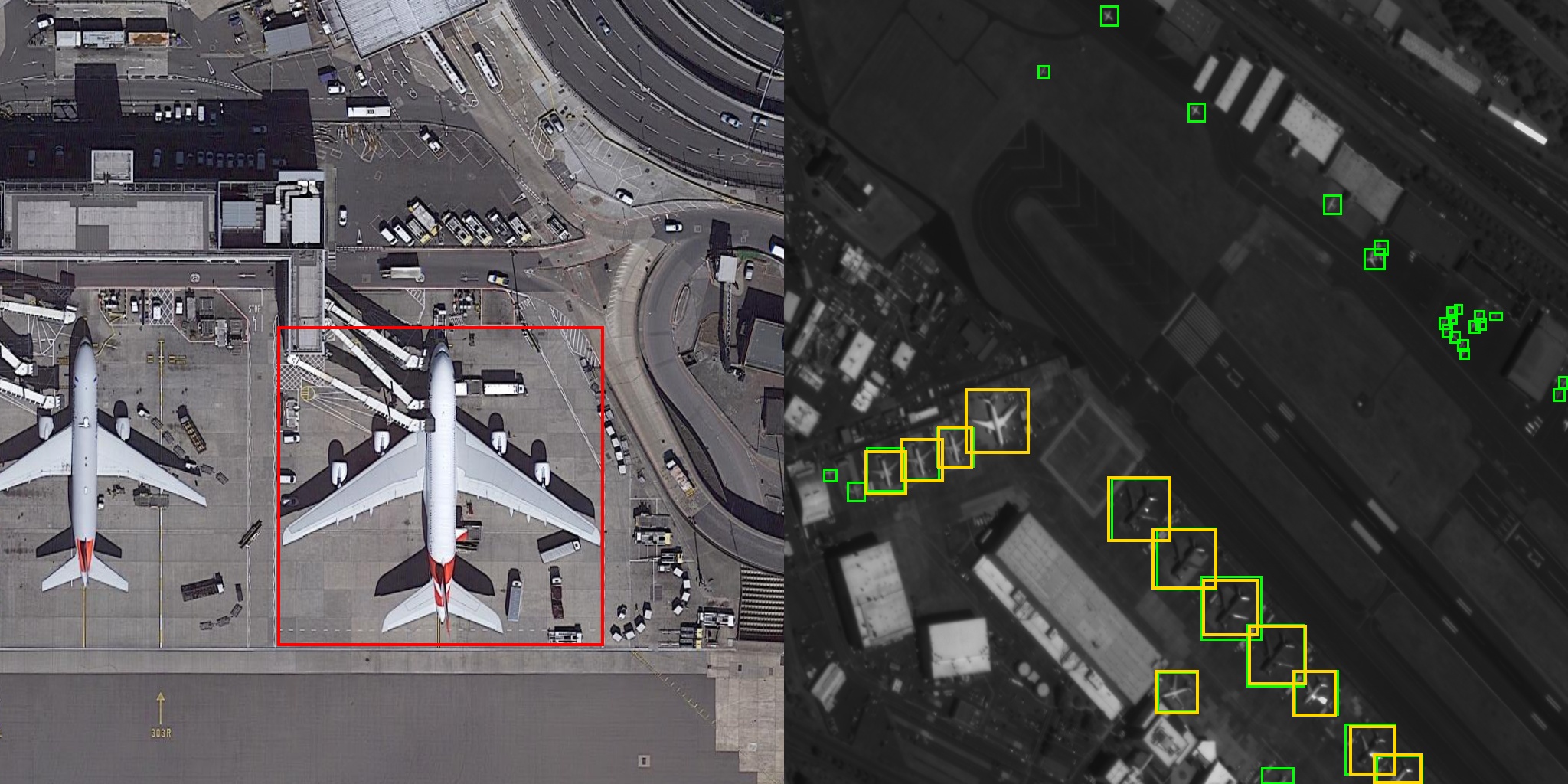}
        \small (b) Missed grounding in a dense airplane scene.
    \end{minipage}

    \caption{Representative errors of Ground3. Red, green, yellow, and cyan boxes indicate the reference target, ground truth, correct predictions, and erroneous predictions, respectively. Both ground-truth and predicted category labels are shown in (a) to highlight the reference-category confusion.}
    \label{fig:failure_cases}
\end{figure}

\noindent
\textbf{Failure Cases.}
Despite its strong overall performance across Ground3-Bench, Ground3 is not uniformly reliable across all inputs. Figure~\ref{fig:failure_cases} presents two representative failure cases. For example, when the referenced category closely resembles other categories present in the scene, Ground3 can misinterpret the visual reference and consequently localize the wrong category in the target image; and when many small instances are closely packed, the autoregressive decoder may return only a subset of them. These limitations motivate future work on enabling the model to interpret visual references more accurately and decode more reliably in dense scenes.

\FloatBarrier
\section{More Ablation Studies}
\label{sec:ablation}

\noindent
\textbf{Effect of Visual Prompt Types.}
To evaluate the effect of different visual prompt types, we construct a dedicated test set from NWPU and DOTA, since not every sample in Ground3-Bench provides all three prompt types (bounding box, mask, and point). Table~\ref{tab:nwpu_prompt_comparison_sup} reports BBox, Mask, and Point prompt results on this test set. BBox prompts achieve 72.9 overall F1, compared with 71.4 for Point and 71.2 for Mask, and show the clearest advantage in the cross-dataset aggregate (79.1 vs.\ 65.8 for both alternatives). This advantage may arise because a box can fully enclose the target while leaving its interior unobscured, thereby preserving both the object's appearance and its complete spatial extent. Notably, although fewer training samples are available for Mask and Point prompts, both still achieve competitive performance, demonstrating Ground3's ability to accommodate multiple visual prompt formats.
\begin{table}[!htbp]
\centering
\small
\setlength{\tabcolsep}{4pt}
\begin{tabular}{c c c c c c c c}
\toprule
\multirow{2}{*}{\textbf{Prompt Type}}
& \multicolumn{3}{c}{\textbf{Within-dataset}}
& \multicolumn{3}{c}{\textbf{Cross-dataset}}
& \multirow{2}{*}{\textbf{Overall}} \\
\cmidrule(lr){2-4}\cmidrule(lr){5-7}
& NWPU-NWPU
& DOTA-DOTA
& Overall
& NWPU-DOTA
& DOTA-NWPU
& Overall
& \\
\midrule
Point
& 86.0 & 67.4 & \cellcolor{overallcolor}72.4 & 66.1 & 76.5 & \cellcolor{overallcolor}65.8 & \cellcolor{overallcolor}71.4 \\
Mask
& 85.8 & \textbf{69.3} & \cellcolor{overallcolor}73.6 & 66.0 & 78.4 & \cellcolor{overallcolor}65.8 & \cellcolor{overallcolor}71.2 \\
\midrule
\textbf{BBox}
& \textbf{90.2} & 66.0 & \cellcolor{overallcolor}\textbf{74.6} & \textbf{72.1} & \textbf{86.9} & \cellcolor{overallcolor}\textbf{79.1} & \cellcolor{overallcolor}\textbf{72.9} \\
\bottomrule
\end{tabular}
\caption{Effectiveness evaluation of different visual prompt types on a dedicated test set constructed from NWPU and DOTA. All results are reported in F1-score (\%).}
\label{tab:nwpu_prompt_comparison_sup}
\end{table}
\FloatBarrier

\noindent
\textbf{Visual Reference Input Strategies.}
To study the effect of the visual reference input strategy on grounding performance, we conduct this ablation during Stage 1 (grounding warmup). Table~\ref{tab:reference_input_ablation} compares cropped and rendered visual references. Ground3 adopts rendered references, where the prompt is overlaid on the reference image before encoding. Rendered references improve overall F1 from 50.0 to 67.6, with a particularly large change on SAR\refto{}OPT (13.9 to 56.7), while increasing LLM GFLOPs only from 1237.91 to 1250.95. They preserve contextual cues and avoid resizing a cropped object patch to the full input resolution. Although this introduces background redundancy, our proposed reference-token compression (Table~\ref{tab:compression_ratio_ablation_sup}) removes this redundancy without sacrificing accuracy, while reducing computation below that of cropped references.

\begin{table*}[htbp]
\centering
\small
\setlength{\tabcolsep}{5pt}
\renewcommand{\arraystretch}{1.15}
\begin{tabular}{c c c c c c c c c c c c}
\toprule
\multicolumn{2}{c}{\textbf{Budget}} &
&
\multicolumn{7}{c}{\textbf{Visual Reference}} &
\multicolumn{2}{c}{\textbf{GFLOPs}} \\
\cmidrule(lr){1-2}
\cmidrule(lr){4-10}
\cmidrule(lr){11-12}
\multirow{2}{*}{\textbf{Global}} 
& \multirow{2}{*}{\textbf{Spatial}} 
& \textbf{Method}
& \multicolumn{3}{c}{\textbf{OPT\refto{}OPT}} 
& \textbf{OPT\refto{}SAR}
& \textbf{SAR\refto{}OPT}
& \textbf{SAR\refto{}SAR}
& \multirow{2}{*}{\textbf{Overall}}
& \multirow{2}{*}{\textbf{LLM}} 
& \multirow{2}{*}{\textbf{Total}} \\
\cmidrule(lr){4-6}
\cmidrule(lr){7-7}
\cmidrule(lr){8-8}
\cmidrule(lr){9-9}
& &
& \shortstack{\textit{Within-}\\\textit{dataset}}
& \shortstack{\textit{Cross-}\\\textit{dataset}}
& \textit{Overall}
& \shortstack{\textit{Cross-}\\\textit{modal}}
& \shortstack{\textit{Cross-}\\\textit{modal}}
& \textit{Mixed}
& 
& 
& \\
\midrule
\multicolumn{12}{l}{\textbf{Cropped Reference}} \\
1 & 1 & - & 62.4 & 31.3 & \cellcolor{overallcolor}56.5 & 80.9 & 13.9 & \textbf{78.6} & \cellcolor{overallcolor}50.0 & 1237.91 & 6742.29 \\
\midrule
\multicolumn{12}{l}{\textbf{Rendered Reference}} \\
1 & 1 & - & \textbf{69.3} & \textbf{50.3} & \cellcolor{overallcolor}\textbf{66.4} & \textbf{82.1} & \textbf{56.7} & 77.8 & \cellcolor{overallcolor}\textbf{67.6} & 1250.95 & 6755.34 \\
\bottomrule
\end{tabular}
\caption{
Ablation of the visual reference input strategy. \emph{Cropped Reference} crops and resizes the object region as the visual reference; \emph{Rendered Reference} renders the visual prompt on the original reference image. F1-scores (\%) are at IoU\,=\,0.5, single-class prompting; GFLOPs are for visual-reference inputs.
}
\label{tab:reference_input_ablation}
\end{table*}

\begin{figure*}[!htbp]
    \centering
    \includegraphics[width=0.90\textwidth]{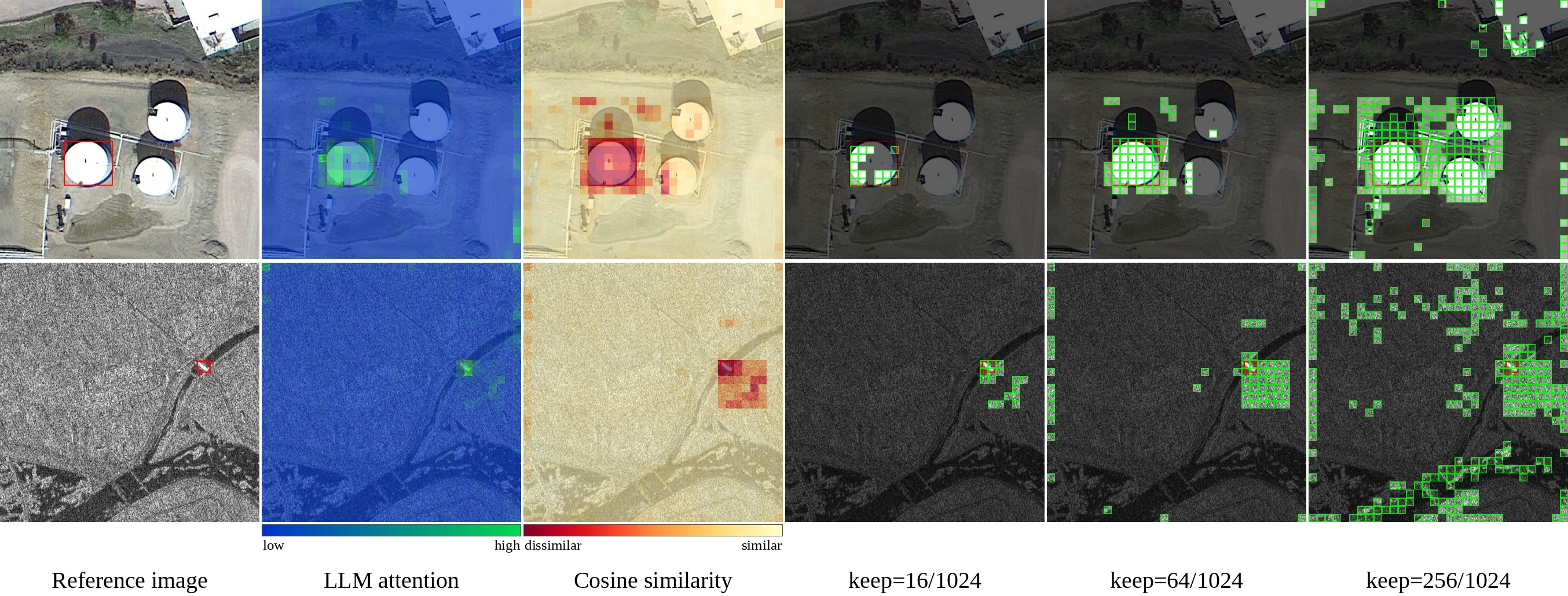}
    \caption{
    \textbf{Visualization of reference token compression.} From left to right: the reference image with a red-BBox prompt; full-token LLM attention (green indicates higher attention); target-anchored cosine similarity (red indicates less redundancy); and retained tokens at three budgets. The rows show OPT and SAR references.}
    \label{fig:compression_stadium}
\end{figure*}

\noindent
\textbf{Detailed Token-Budget Ablation.}
Figure~\ref{fig:compression_stadium} visualizes the retained reference tokens, while Table~\ref{tab:compression_ratio_ablation_sup} compares the compression strategies across fixed and adaptive spatial-token budgets.

\begin{table*}[!htbp]
    \centering
    \footnotesize
    \setlength{\tabcolsep}{4.5pt}
    \renewcommand{\arraystretch}{0.90}
        \begin{tabular}{c l c c c c c c c c c}
            \toprule
            \multirow{3}{*}{\textbf{Spatial Budget}} &
            \multirow{3}{*}{\textbf{Method}} &
            \multicolumn{7}{c}{\textbf{Visual Reference}} &
            \multicolumn{2}{c}{\textbf{GFLOPs}} \\
            \cmidrule(lr){3-9}\cmidrule(lr){10-11}
            &
            & \multicolumn{3}{c}{\textbf{OPT\refto{}OPT}}
            & \textbf{OPT\refto{}SAR}
            & \textbf{SAR\refto{}OPT}
            & \textbf{SAR\refto{}SAR}
            & \multirow{2}{*}{\textbf{Overall}}
            & \multirow{2}{*}{\textbf{LLM}}
            & \multirow{2}{*}{\textbf{Total}} \\
            \cmidrule(lr){3-5}
            \cmidrule(lr){6-6}
            \cmidrule(lr){7-7}
            \cmidrule(lr){8-8}
            &
            & \shortstack{\textit{Within-}\\\textit{dataset}}
            & \shortstack{\textit{Cross-}\\\textit{dataset}}
            & \textit{Overall}
            & \shortstack{\textit{Cross-}\\\textit{modal}}
            & \shortstack{\textit{Cross-}\\\textit{modal}}
            & \textit{Mixed}
            &
            & & \\
            \midrule
            0     & -      & 50.6 & 27.3 & \cellcolor{overallcolor}46.7 & 61.8 & 12.5 & 65.6 & \cellcolor{overallcolor}41.2 & 578.39 & 6082.78 \\

            \midrule
            1/64    & random & 56.9 & 32.2 & \cellcolor{overallcolor}53.4 & 62.2 & 13.9 & 67.1 & \cellcolor{overallcolor}47.7 & 596.72 & 6101.11 \\
            1/64    & VisionZip & 52.8 & 29.0 & \cellcolor{overallcolor}48.5 & 62.3 & 13.3 & 66.9 & \cellcolor{overallcolor}42.8 & 589.10 & 6093.52 \\
            1/64    & cosine$^{\star}$ & 72.6 & 60.6 & \cellcolor{overallcolor}71.5 & 83.4 & 62.1 & 82.4 & \cellcolor{overallcolor}72.1 & 611.01 & 6115.39 \\
            1/64    & cosine & 73.5 & 60.6 & \cellcolor{overallcolor}72.1 & 83.2 & 75.0 & 82.3 & \cellcolor{overallcolor}73.2 & 610.13 & 6114.51 \\

            \midrule
            1/16    & random & 64.3 & 36.9 & \cellcolor{overallcolor}60.1 & 83.2 & 17.9 & 70.3 & \cellcolor{overallcolor}56.6 & 626.42 & 6130.81 \\
            1/16    & VisionZip & 59.5 & 35.6 & \cellcolor{overallcolor}56.7 & 62.3 & 16.6 & 67.8 & \cellcolor{overallcolor}51.6 & 622.65 & 6127.16 \\
            1/16    & cosine$^{\star}$ & 72.6 & 52.3 & \cellcolor{overallcolor}71.1 & 83.0 & 72.8 & 82.1 & \cellcolor{overallcolor}72.0 & 636.45 & 6140.84 \\
            1/16    & cosine & 76.3 & 56.5 & \cellcolor{overallcolor}75.6 & 82.8 & 75.5 & 81.6 & \cellcolor{overallcolor}76.9 & 635.89 & 6140.27 \\

            \midrule
            1/4   & random & 71.0 & 53.3 & \cellcolor{overallcolor}68.8 & 83.7 & 35.5 & 82.1 & \cellcolor{overallcolor}68.9 & 744.16 & 6248.55 \\
            1/4    & VisionZip & 77.0 & 61.5 & \cellcolor{overallcolor}76.2 & 83.7 & 73.1 & 81.9 & \cellcolor{overallcolor}77.1 & 749.49 & 6254.28 \\
            1/4    & cosine$^{\star}$ & 74.1 & 51.4 & \cellcolor{overallcolor}72.5 & 82.2 & 73.7 & 82.2 & \cellcolor{overallcolor}73.7 & 746.99 & 6251.37 \\
            1/4    & cosine & 77.0 & 50.9 & \cellcolor{overallcolor}74.8 & 83.2 & 73.4 & 81.9 & \cellcolor{overallcolor}76.3 & 751.17 & 6255.55 \\

            \midrule
            adaptive & region & 77.4 & 59.2 & \cellcolor{overallcolor}75.9 & 82.8 & 49.2 & 82.3 & \cellcolor{overallcolor}76.6 & 619.87 & 6124.26 \\

            \midrule
            1  & - & 76.8 & 56.6 & \cellcolor{overallcolor}75.7 & 82.3 & 75.2 & 82.6 & \cellcolor{overallcolor}76.9 & 1231.60 & 6735.99 \\

            \bottomrule
    \end{tabular}
    \caption{
        Training-free reference-token compression. Spatial Budget is the retained fraction; budget 0 keeps only the global token. \emph{cosine} and \emph{cosine$^{\star}$} use target- and reference-global anchors; \emph{region} uses the reference box expanded by 10\% (38.1 tokens on average). All variants use the final Stage-3 checkpoint; F1-scores (\%) are at IoU\,=\,0.5, and GFLOPs are for visual-reference inputs.
    }
    \label{tab:compression_ratio_ablation_sup}
\end{table*}

\FloatBarrier
Under tight budgets, target-anchored cosine selection outperforms random selection and VisionZip. At $1/64$, it obtains 73.2 overall F1, compared with 47.7 and 42.8, respectively. At $1/16$, it matches the full-token result at 76.9 while reducing LLM GFLOPs from 1231.60 to 635.89 (48.4\%).

The target-global anchor outperforms the reference-global variant (cosine$^{\star}$) at every budget. Ground3's contrastive alignment places OPT and SAR representations in a shared space, enabling the target global token to serve as a cross-sensor anchor. Nevertheless, cosine$^{\star}$ achieves 72.0--73.7 overall F1 without the target image and provides a practical alternative when reference and target representations are not comparably aligned.

The region baseline reaches 76.6 overall F1 with 38.1 spatial tokens on average and 619.87 LLM GFLOPs. However, it drops to 49.2 on SAR\refto{}OPT, compared with 75.5 for target-anchored cosine at a similar cost, and trails the $1/16$ cosine result overall (76.6 vs.\ 76.9). Region selection also requires box geometry and a fixed 10\% expansion, so its budget varies with prompt extent and is less readily transferable across prompt types and scales.

Figure~\ref{fig:compression_stadium} visualizes target-anchored cosine selection under different token budgets. At keep\,=\,16/1024, retained tokens concentrate around the prompted foreground object in both OPT and SAR examples, consistent with the LLM attention maps; larger budgets progressively include surrounding structures and broader context. These patterns validate the rationale behind our target-anchored cosine selection strategy.

\noindent
\textbf{Modality Classifier Routing.}
The ModalityFFN experts require per-image OPT/SAR routing labels, which may not always be available as metadata. We therefore train a lightweight standalone classifier on Ground3-160K using the same preprocessing for target images and rendered visual-prompt references. This classifier remains decoupled from Ground3 and reaches 99.15\% validation accuracy. As shown in Table~\ref{tab:classifier_route_inference_sup}, predicted routing produces negligible performance changes under both the visual-reference and text-reference settings. Thus, it can replace explicit modality metadata at inference time.

\noindent
\begin{minipage}{\textwidth}
\centering
\footnotesize
\setlength{\tabcolsep}{1.5pt}
\renewcommand{\arraystretch}{1.0}
\begin{tabular}{l c c c c c c c c c c c}
\toprule
& & \multicolumn{7}{c}{\textbf{Visual Reference}} & \multicolumn{3}{c}{\textbf{Text Reference}} \\
\cmidrule(lr){3-9}\cmidrule(lr){10-12}
\textbf{Routing Source} & \textbf{Clf. Acc.}
& \multicolumn{3}{c}{\textbf{OPT\refto{}OPT}} & \textbf{OPT\refto{}SAR} & \textbf{SAR\refto{}OPT} & \textbf{SAR\refto{}SAR} & \multirow{2}{*}{\textbf{Overall}}
& \textbf{TEXT\refto{}OPT} & \textbf{TEXT\refto{}SAR} & \multirow{2}{*}{\textbf{Overall}} \\
\cmidrule(lr){3-5}
\cmidrule(lr){6-6}
\cmidrule(lr){7-7}
\cmidrule(lr){8-8}
\cmidrule(lr){10-10}
\cmidrule(lr){11-11}
& & \shortstack{\textit{Within-}\\\textit{dataset}} & \shortstack{\textit{Cross-}\\\textit{dataset}} & \textit{Overall}
& \shortstack{\textit{Cross-}\\\textit{modal}} & \shortstack{\textit{Cross-}\\\textit{modal}} & \textit{Mixed}
& & \shortstack{\textit{Cross-}\\\textit{modal}} & \shortstack{\textit{Cross-}\\\textit{modal}} & \\
\midrule
Metadata route & -- & 76.8 & 56.6 & \cellcolor{overallcolor}75.7 & 82.3 & 75.2 & 82.6 & \cellcolor{overallcolor}76.9 & 74.6 & 82.5 & \cellcolor{overallcolor}75.6 \\
Classifier route & 99.15 & 76.8 & 56.7 & \cellcolor{overallcolor}75.8 & 82.3 & 75.2 & 82.6 & \cellcolor{overallcolor}76.9 & 74.7 & 82.5 & \cellcolor{overallcolor}75.7 \\
\bottomrule
\end{tabular}
\captionof{table}{
Metadata-based and classifier-predicted OPT/SAR routing on Ground3-Bench. Clf.\ Acc.\ is validation accuracy (\%); grounding results are F1-scores (\%) at IoU\,=\,0.5.
}
\label{tab:classifier_route_inference_sup}
\end{minipage}

\end{document}